\pdfoutput=1
\documentclass[10pt,twocolumn,letterpaper]{article}

\usepackage[pagenumbers]{cvpr}

\usepackage{multirow}
\usepackage{array}
\usepackage{bm}
\usepackage{colortbl}
\usepackage{pifont}
\usepackage{placeins}
\usepackage{dblfloatfix}

\graphicspath{{figures/}}

\definecolor{best}{RGB}{198,222,227}
\definecolor{second}{RGB}{230,240,242}
\newcommand{\cmark}{\ding{51}}
\newcommand{\xmark}{\ding{55}}

\AtBeginEnvironment{table}{\renewcommand{\arraystretch}{0.9}}
\AtBeginEnvironment{table*}{\renewcommand{\arraystretch}{0.9}}

\makeatletter\def\@flsetnum#1{}\makeatother

\usepackage{algorithm}
\usepackage{algpseudocode}
\AtEndPreamble{\crefname{algorithm}{Alg.}{Algs.}\Crefname{algorithm}{Algorithm}{Algorithms}\crefname{appendix}{Sec.}{Secs.}\Crefname{appendix}{Section}{Sections}}
\makeatletter\newcommand{\Cont}{\Statex\hspace*{\dimexpr\ALG@thistlm+1em\relax}}\makeatother

\definecolor{cvprblue}{rgb}{0.21,0.49,0.74}
\usepackage[pagebackref,breaklinks,colorlinks,allcolors=cvprblue]{hyperref}

\newcommand{\method}{TweenGS\xspace}
\newcommand{\vggto}{VGGT-$\Omega$\xspace}
\newcommand{\rtdag}{RetimeGS$^\dagger$\xspace}
\newcommand{\dB}{\,dB\xspace}

\newcommand{\best}[1]{\cellcolor{best}\textbf{#1}}
\newcommand{\second}[1]{\cellcolor{second}#1}
\newcommand{\halfdt}{\text{\textonehalf}\Delta t}
\newcommand{\tmid}[1][k]{{t_{#1}+\halfdt}}
\title{TweenGS: Supervising 4D Gaussians Between Captured Frames}

\author{%
Jingong Chen$^{1,2,*}$\quad
Qingwen Zhang$^{3}$\quad
Sanghyeon Jun$^{1}$\quad
Yunhao Cheng$^{1}$\\
Chulwoo Pack$^{1}$\quad
Kyle Gao$^{2}$\quad
Kwanghee Won$^{1,*}$\\[0.5em]
{\normalsize $^{1}$South Dakota State University\quad
$^{2}$Aalto University\quad
$^{3}$KTH Royal Institute of Technology}\\
{\small $^{*}$Corresponding authors}%
}

\begin{document}

\twocolumn[{%
\renewcommand\twocolumn[1][]{#1}%
\maketitle
\vspace{-2.9em}
\begin{center}
\captionsetup{type=figure}
\includegraphics[width=\textwidth]{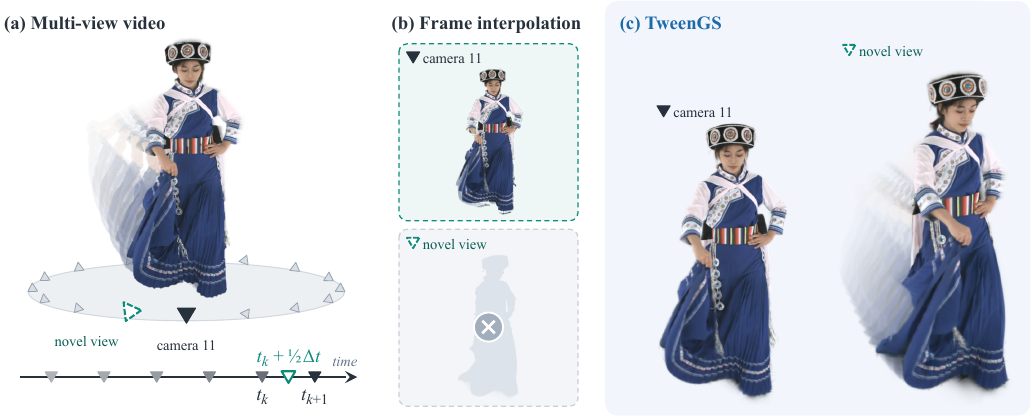}
\vspace{-1.5em}
\captionof{figure}{\textbf{\method} fits 4D Gaussians to multi-view video (a) and to motion-corrected intermediate frames at the interval midpoints $\tmid$.
A frame interpolator predicts frames at $\tmid$ only for the captured cameras (b), whereas \method renders any view at any time (c).
DNA-Rendering~\cite{dnarendering} clip 0206\_04 at $15$\,fps, with trails of earlier captured frames (a) and of renderings every half frame (c).}
\label{fig::teaser}
\end{center}%
\vspace{0.6em}
}]

\begin{abstract}
4D Gaussian Splatting enables free-viewpoint, continuous-time reconstruction from multi-view video. However, its accuracy at unobserved timestamps remains below per-camera video frame interpolation for human performance. Yet, video frame interpolation cannot synthesize novel viewpoints. Motivated by this, we present \textbf{\method}, which reduces reconstruction errors at inter-frame timestamps by leveraging inter-frame attention-based interpolation. To avoid interpolation errors from straight-line motion assumptions, we introduce \textit{motion correction} which  moves the pixels of the interpolated frames onto the curved paths implied by the four nearest captured frames. We then address insufficient temporal supervising using \textit{midpoint supervision}, fits the Gaussians of each interval to the corrected frames of every camera.
Because the interpolator is needed only during training, the trained Gaussians render any viewpoint on their own.
For playback, \textit{opacity-ranked compression} keeps the most opaque Gaussians in a single file that a desktop GPU renders in real time.
On Stage-Capture, \method is more accurate than four other 4D scene representation methods at the training cameras and, on average, at held-out cameras, and is comparable to frame interpolation.
On DNA-Rendering, its mean PSNR exceeds that of every method we evaluate.
Project Page: \url{https://jingong-chen.github.io/TweenGS/}
\vspace{-5pt}
\end{abstract}
\section{Introduction}
\label{sec::intro}
\begin{figure*}[t]
\centering
\includegraphics[width=\textwidth]{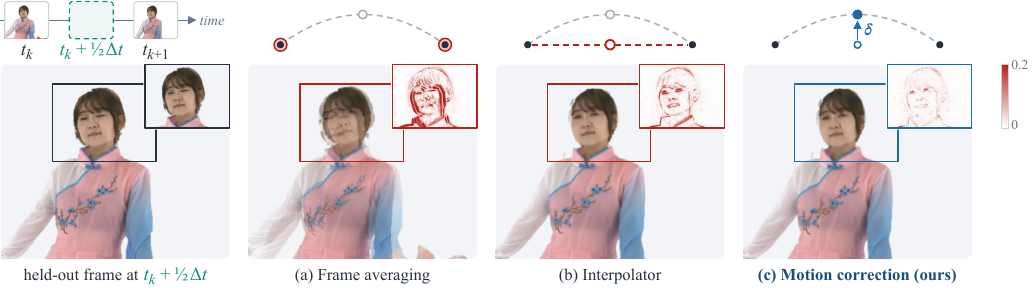}
\caption{\textbf{Targets at the interval midpoint.} A dancer from a DNA-Rendering~\cite{dnarendering} clip with every other frame held out. The frame of one camera at $\tmid$ is held out (top left), and the targets come from (a) averaging the two captured frames, (b) EMA-VFI and (c) motion correction ($\bm{\delta}$, \cref{eq::mc}).
Each marker shows a moving point, its true path (gray) and its position in the target.
The inset of each target shows its absolute error against the held-out frame in the boxed region, from white (0) to red (0.2).
The region is chosen to show differences.}
\label{fig::motiv}
\end{figure*}

Viewing a captured performance from any viewpoint at any time is a long-standing goal of immersive media~\cite{collet2015fvv,dou2016fusion4d,guo2019relightables,broxton2020immersive,isik2023humanrf,4k4d}.
Dynamic extensions of 3D Gaussian Splatting~\cite{kerbl3Dgaussians} pursue this goal by fitting 4D Gaussians to multi-view video, either by deforming a canonical set of Gaussians~\cite{yang2024deformable,wu20244d,huang2024scgs} or by giving each Gaussian its own trajectory and temporal support~\cite{luiten2024dynamic,li2024spacetime,yang2024realtime4dgs,duan20244drotor,lee2024ex4dgs,retimegs}, but each camera records frames only at discrete timestamps.

For human performance capture, between two consecutive captured frames, a hand or a sleeve follows a path that no camera records.
Because 4D Gaussians are usually fitted only to the captured frames, they must infer this path from their motion model.
Between frames, existing 4D Gaussian methods are less accurate than per-camera video frame interpolation.
On nine Stage-Capture scenes, EMA-VFI~\cite{emavfi} is more accurate midway between captured frames than every prior 4D method we evaluate, and its mean PSNR exceeds every mean reported by RetimeGS~\cite{retimegs} on these scenes.
Yet an interpolator renders only the captured cameras, whereas 4D Gaussians render any viewpoint.
We therefore seek 4D Gaussians that match the accuracy of interpolation between frames while retaining this freedom of viewpoint.

Part of this gap arises in methods that make each Gaussian of the performer visible only within one interval between two captured timestamps: at the interval's midpoint, its Gaussians must form almost the whole performer, yet no captured frame supervises them there (\cref{fig::method}, left).
To constrain 4D Gaussians between frames, existing methods limit the temporal support of each Gaussian~\cite{li2024spacetime,lee2024ex4dgs,retimegs}, fit its motion to optical flow~\cite{gaussianflow,retimegs}, or fit frames that a 2D model generates~\cite{chen20254dslomo,xiao2025vdegaussian} or interpolates~\cite{zhang2022portable,shen2025ps4pro,jiang2024consistent4d}.
The first two still rely only on the captured frames, so the midpoints receive no image, while generated frames add content that no camera observed.
Interpolated frames can supervise the interval midpoints, but their benefit depends on how accurately they place the moving content.
Averaging the two frames duplicates the moving content (\cref{fig::motiv}a) and performs worse than using no intermediate frames at all.
A two-frame interpolator moves content along a straight path and thus misplaces it under nonlinear motion (\cref{fig::motiv}b).

\method addresses the aforementioned gap by supervising every interval midpoint with motion-corrected intermediate frames from all cameras (\cref{fig::teaser,fig::method}). 
To reduce the straight-path error, \textit{motion correction} moves each pixel of an interpolated frame onto the quadratic path~\cite{xu2019quadratic} implied by the nearest captured frames of its camera (\cref{fig::motiv}c).
\textit{Midpoint supervision} then fits the Gaussians of each interval to the corrected frames at its midpoint.
Since these Gaussians must form the whole performer there on their own, \textit{performer-centered capacity} moves Gaussians from the static background to the performer and keeps each performer Gaussian within its interval.
The interpolator runs only before training, so the 4D Gaussians alone render any viewpoint at any time.
For playback within a device budget, \textit{opacity-ranked compression} keeps only the most opaque Gaussians in a single file, which a desktop GPU renders in real time.
Our contributions are threefold:
\begin{itemize}[leftmargin=*]\itemsep2pt
\item We show that prior 4D Gaussian methods are less accurate than video frame interpolation at interval midpoints, and that, under nonlinear motion, much of the error of interpolated frames is due to misplaced moving content.
\item We propose \method, which trains 4D Gaussians with \textit{midpoint supervision} on \textit{motion-corrected} intermediate frames and with \textit{performer-centered capacity}, and renders them without the interpolator after \textit{opacity-ranked compression}.
\item We show that, in PSNR, \method nearly matches video frame interpolation on Stage-Capture and sets the state of the art between frames on DNA-Rendering. It is the most accurate of five 4D methods at the training cameras of every Stage-Capture scene and on average at held-out cameras, and it renders in real time on a desktop GPU.
\end{itemize}
\section{Related Work}
\label{sec::related}

\subsection{Dynamic Gaussian Splatting}
Between captured frames, 4D reconstruction methods rely on motion models: dynamic radiance fields~\cite{mildenhall2020nerf,lombardi2019neural,dynerf} deform a canonical scene~\cite{pumarola2021dnerf,park2021nerfies,park2021hypernerf}, follow scene flow~\cite{nsff,gao2021dynamic,dynibar} or factorize space and time~\cite{fridovichkeil2023kplanes,cao2023hexplane,attal2023hyperreel,song2023nerfplayer}, as do dynamic 3D Gaussian Splatting~\cite{kerbl3Dgaussians} methods.
Deformation-based ones condition a field on time: an MLP in Deformable 3D Gaussians (Deform-GS)~\cite{yang2024deformable}, a factorized feature field in 4D Gaussian Splatting (4DGaussians)~\cite{wu20244d}, sparse control points in SC-GS~\cite{huang2024scgs}, and per-Gaussian embeddings, dual-domain motion or hash grids in others~\cite{bae2024ed3dgs,lin2024gaussianflow4d,xu2024grid4d}.
Others give each Gaussian its own trajectory and temporal support: Dynamic 3D Gaussians~\cite{luiten2024dynamic} tracks them per frame, 4DGS~\cite{yang2024realtime4dgs} and 4D-Rotor Gaussians~\cite{duan20244drotor} slice 4D Gaussians in time, Spacetime Gaussians (STGS)~\cite{li2024spacetime} adds temporal opacity and polynomial motion, and Ex4DGS~\cite{lee2024ex4dgs} interpolates keyframes.
GaussianFlow~\cite{gaussianflow} adds optical-flow supervision, and SPIN-4DGS~\cite{kim2026spin4dgs} targets large displacements.
RetimeGS~\cite{retimegs} reports ghosting and blur between frames in both families and counters them with triple rendering, a flow-supervised Catmull-Rom path~\cite{catmullrom1974} and a temporal opacity that binds each moving Gaussian to one interval.
All fit only captured frames; \method adds intermediate ones.
For playback, Gaussians are compressed~\cite{fan2024lightgaussian,lee2024compact3dgs,lu2024scaffold,niemeyer2024radsplat,niedermayr2024compressed,girish2024eagles,chen2024hac,fang2024minisplatting,mallick2024taming,katsumata2024compact,jiang2024hifi4g,wu2025swift4d,yuan20251000fps} or streamed~\cite{threedgstream,queen,videogs}, and VR-GS~\cite{jiang2024vrgs} renders them in VR.

\subsection{Frame Interpolation as Supervision}

Video frame interpolation warps two frames with estimated optical flow~\cite{superslomo,toflow,dain,softsplat}, estimates the intermediate flow directly~\cite{rife,ifrnet}, or uses attention and correlation~\cite{cain,amt}.
FILM~\cite{film} and XVFI~\cite{sim2021xvfi} share weights across scales, QVI~\cite{xu2019quadratic} fits quadratic motion, EMA-VFI~\cite{emavfi} uses inter-frame attention, and others use transformers, recurrent pyramids, global matching, state-space models, bidirectional motion fields or latent diffusion~\cite{lu2022vfiformer,jin2023uprnet,sgmvfi,vfimamba,bimvfi,danier2024ldmvfi}.
On a dense linear camera array, Daly and Kokaram~\cite{daly2025multicamera} find interpolators more accurate than 3D Gaussian Splatting on real but not synthetic captures.
Interpolated frames also supervise radiance fields: Zhang~\etal~\cite{zhang2022portable} add Super SloMo frames to a dynamic NeRF, PS4PRO~\cite{shen2025ps4pro} augments training images, Consistent4D~\cite{jiang2024consistent4d} adds an interpolation-consistency loss, and a sparse-view 4D Gaussian method~\cite{wang2026sparse4dgs} supervises intermediate timestamps.
Generated frames serve the same role: ReconFusion~\cite{wu2024reconfusion}, CAT4D~\cite{wu2025cat4d}, VDEGaussian~\cite{xiao2025vdegaussian}, 4DSloMo~\cite{chen20254dslomo} and Difix3D+~\cite{wu2025difix3d} distill diffusion outputs into 3D or 4D, and BulletGen~\cite{rozumny2026bulletgen} fits monocular 4D Gaussians to views generated at frozen timestamps.
For bullet time, BTimer~\cite{liang2025btimer} predicts Gaussians at any timestamp of a monocular video, and BulletTime~\cite{wang2026bullettime} decouples time and camera pose in video generation.
Closest to ours, the 2D Lifting baseline of RetimeGS~\cite{retimegs} fits STGS to FILM frames of each view; \method instead corrects the position of moving content in each interpolated frame.
\section{Method}
\label{sec::method}

\begin{figure*}[t]
\centering
\includegraphics[width=\textwidth]{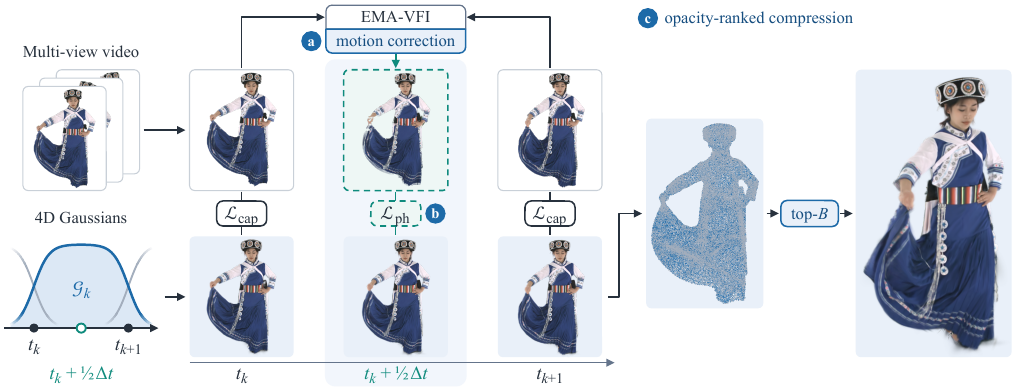}
\caption{\textbf{Overview.} Before training, EMA-VFI predicts every camera's frame at $\tmid$ (dashed), and (a) \textit{motion correction} moves its pixels onto the curved paths implied by the captured frames.
Almost only the group $\mathcal{G}_k$ and the static Gaussians are visible at $\tmid$ (left, temporal opacity of the groups).
(b) \textit{Midpoint supervision} (shaded) fits their rendering there (bottom) to the corrected frame above it with the photometric loss $\mathcal{L}_{\mathrm{ph}}$, as the captured-frame objective $\mathcal{L}_{\mathrm{cap}}$ does at $t_k$ and $t_{k+1}$.
(c) \textit{Opacity-ranked compression} keeps the most opaque Gaussians (blue; others gray) in one file for rendering any view at any time (right).
The images show the dancer of \cref{fig::teaser}.}
\label{fig::method}
\end{figure*}
\begin{table*}[!tb]\centering\footnotesize
\setlength{\tabcolsep}{3.1pt}
\caption{\textbf{Comparison on Stage-Capture and DNA-Rendering.} Foreground PSNR$\uparrow$ (dB) at the interval midpoints of all $32$ cameras, per scene and over the validation (Val.), test (Test) and all nine scenes (All), with foreground SSIM$\uparrow$ and masked LPIPS$\downarrow$ (AlexNet in our measurements) over all nine. The DNA column is the mean foreground PSNR$\uparrow$ of the ten DNA-Rendering clips trained at $7.5$\,fps. Here and in \cref{tab::hc}, \colorbox{best}{\textbf{best}} and \colorbox{second}{second best} are shaded per column among the retrained 4D methods and \method. $^\dagger$ marks our implementation, $^\ddagger$ 2D frame interpolation and $^\S$ numbers reported in~\cite{retimegs} under its method names, where Deform-GS denotes~\cite{wu20244d}, with Val.\ and Test means from its per-scene values. EMA-VFI runs in its official setting. The fast setting of \method uses $10$k iterations. PickD., NewUn., OpenC., PassD.\ and PutC.\ abbreviate PickupDoll, NewUndress, OpenCase, PassDoll and PutComputer.}
\label{tab::main}
\begin{tabular}{lccccccccccccccc}
\toprule
 & \multicolumn{3}{c}{Validation} & \multicolumn{6}{c}{Test} & \multicolumn{3}{c}{Mean PSNR$\uparrow$} & \multicolumn{2}{c}{All} & DNA\\
\cmidrule(lr){2-4}\cmidrule(lr){5-10}\cmidrule(lr){11-13}\cmidrule(lr){14-15}\cmidrule(lr){16-16}
Method & Walk & Bear & PickD. & Doll & NewUn. & OpenC. & PassD. & PutC. & Stretch & Val. & Test & All & SSIM$\uparrow$ & LPIPS$\downarrow$ & PSNR$\uparrow$\\
\midrule
\multicolumn{16}{l}{\textit{Reported in RetimeGS~\cite{retimegs}}}\\
Deform-GS$^\S$~\cite{wu20244d} & 27.56 & 29.91 & 28.30 & 27.21 & 29.46 & 29.99 & 27.87 & 29.96 & 25.81 & 28.59 & 28.38 & 28.45 & 0.867 & 0.0272 & --\\
STGS$^\S$~\cite{li2024spacetime} & 24.46 & 22.96 & 23.44 & 23.49 & 28.41 & 29.09 & 24.07 & 28.75 & 23.42 & 23.62 & 26.21 & 25.34 & 0.825 & 0.0357 & --\\
GaussianFlow$^\S$~\cite{gaussianflow} & 24.38 & 24.53 & 24.67 & 24.48 & 28.58 & 28.87 & 25.11 & 28.71 & 23.88 & 24.53 & 26.61 & 25.91 & 0.825 & 0.0339 & --\\
2D Lifting$^\S$ & 28.82 & 28.60 & 28.37 & 26.60 & 30.23 & 31.16 & 27.97 & 30.09 & 27.21 & 28.60 & 28.88 & 28.79 & 0.886 & 0.0267 & --\\
RetimeGS$^\S$ & 29.99 & 31.27 & 30.64 & 27.99 & 30.30 & 30.54 & 29.89 & 30.17 & 29.96 & 30.63 & 29.81 & 30.08 & 0.904 & 0.0225 & --\\
\midrule
\multicolumn{16}{l}{\textit{2D frame interpolation, captured cameras only}}\\
FILM$^\ddagger$~\cite{film} & 29.38 & 29.59 & 29.33 & 27.02 & 31.03 & 34.39 & 28.89 & 31.85 & 28.44 & 29.43 & 30.27 & 29.99 & 0.907 & 0.0091 & 24.10\\
EMA-VFI$^\ddagger$~\cite{emavfi} & 30.55 & 30.86 & 31.34 & 28.15 & 31.48 & 34.72 & 30.03 & 31.93 & 29.90 & 30.92 & 31.03 & 31.00 & 0.918 & 0.0112 & 24.63\\
\midrule
\multicolumn{16}{l}{\textit{4D reconstruction, trained in our setting}}\\
Deform-GS~\cite{yang2024deformable} & 21.12 & 22.86 & 22.14 & 20.98 & 25.47 & 26.57 & 21.70 & 25.45 & 19.67 & 22.04 & 23.31 & 22.88 & 0.780 & 0.0496 & 19.11\\
STGS & 20.18 & 21.57 & 21.51 & 21.74 & 26.81 & 26.68 & 22.20 & 26.34 & 20.82 & 21.09 & 24.10 & 23.10 & 0.782 & 0.0597 & 20.14\\
4DGaussians~\cite{wu20244d} & 25.79 & 27.75 & 26.29 & 25.87 & 28.59 & 28.98 & 26.67 & 28.53 & 25.23 & 26.61 & 27.31 & 27.08 & 0.827 & 0.0456 & 22.70\\
RetimeGS$^\dagger$ & 28.81 & 28.47 & 27.44 & 26.73 & 29.10 & 28.51 & 27.97 & 28.51 & 27.86 & 28.24 & 28.11 & 28.16 & 0.851 & 0.0365 & 23.22\\
\addlinespace[2pt]
\method, fast setting & \second{29.82} & \second{30.87} & \second{29.21} & \second{28.36} & \second{30.59} & \second{30.08} & \second{29.10} & \second{30.06} & \second{29.21} & \second{29.97} & \second{29.57} & \second{29.70} & \second{0.881} & \second{0.0314} & \second{24.57}\\
\textbf{\method} & \best{31.14} & \best{31.58} & \best{30.80} & \best{29.08} & \best{31.32} & \best{32.02} & \best{30.21} & \best{31.35} & \best{30.52} & \best{31.17} & \best{30.75} & \best{30.89} & \best{0.902} & \best{0.0233} & \best{25.26}\\
\bottomrule
\end{tabular}
\vspace{-1em}
\end{table*}
\begin{figure*}[t]
\centering
\includegraphics{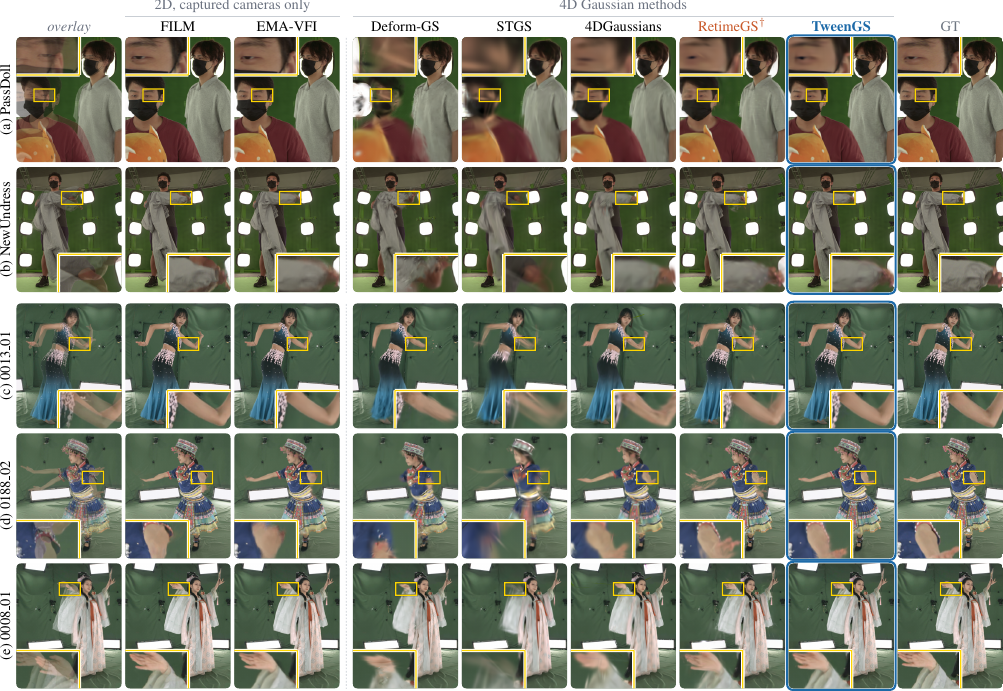}
\caption{\textbf{Qualitative comparison on Stage-Capture and DNA-Rendering.}
Rows (a) and (b) are Stage-Capture scenes and rows (c) to (e) DNA-Rendering clips, trained at $7.5$\,fps.
Each row is an interval midpoint seen by one camera; the first column overlays its two captured frames.
The 4D methods are those of \cref{tab::main}; its reported rows have no renderings.
The images are selected to show visible differences, and the gold box, magnified three times in a corner, lies in the region with the most moving edges in the ground truth.}
\label{fig::qual}
\vspace{-1em}
\end{figure*}

\subsection{Overview}
\label{sec::prelim}

The input is a calibrated multi-view video of one performance (\cref{fig::method}).
Camera $c\in\{0,\dots,C-1\}$ records an image $\bm{I}_{c,k}\in[0,1]^{H\times W\times 3}$ and a foreground mask $\bm{M}_{c,k}\in\{0,1\}^{H\times W}$ at every captured timestamp $t_k$, $k\in\{0,\dots,K\}$, with time normalized to $[0,1]$.
Interval $k$ lies between $t_k$ and $t_{k+1}$, has length $\Delta t$ and midpoint $\tmid$, at which no camera records an image.
The output is 4D Gaussians that render the image $\hat{\bm{I}}_c(t)$ of camera $c$, or of any other viewpoint, at any $t\in[0,1]$.

\noindent\textbf{Representation.}
\method retains the continuous-time Gaussian representation of RetimeGS~\cite{retimegs}, but uses constant rather than linearly varying rotations, which we find yields higher accuracy.
Gaussian $i$ has a scale $\bm{s}_i\in\mathbb{R}^3$, a unit quaternion $\bm{q}_i$, an opacity logit $o_i$, spherical harmonics (SH) coefficients $\bm{h}_i$ of degree three, a temporal mean $\tau_i$ with the left and right half-widths $\ell_i$ and $r_i$ of the window in which it is visible, a pseudo-mean $\bm{\mu}_i\in\mathbb{R}^3$, and three velocities $\bm{v}^{-}_i$, $\bm{v}_i$ and $\bm{v}^{+}_i$.
For nearly every performer Gaussian, the temporal mean is the midpoint of one interval and both half-widths are $\halfdt$, as in RetimeGS, so its window is its interval; static background Gaussians, with $\ell_i>\tfrac{1}{2}$, span several intervals.
We call the Gaussians whose temporal mean is $\tmid$ the group $\mathcal{G}_k$.
The opacity of Gaussian $i$ at $t$ is
\begin{equation}
\label{eq::topac}
\alpha_i(t)=\sigma(o_i)\,\sigma\Bigl(\frac{t-\tau_i+\ell_i}{\gamma}\Bigr)\,\sigma\Bigl(\frac{\tau_i+r_i-t}{\gamma}\Bigr),
\end{equation}
where $\sigma$ is the sigmoid function and $\gamma$ sets the steepness of the window edges; the left factor is one if $\tau_i-\ell_i<0.02$ and the right if $\tau_i+r_i>0.98$, so that no window fades at an end of the clip.
Two groups meet at every interior captured timestamp, and almost only the group of an interval and the static Gaussians are visible at its midpoint.
With the window length $d_i=\ell_i+r_i$, the path of Gaussian $i$ has the control points
\begin{equation}
\label{eq::ctrl}
\begin{aligned}
\bm{p}^{1}_i&=\bm{\mu}_i-\tfrac{1}{2}d_i\bm{v}_i, & \bm{p}^{2}_i&=\bm{\mu}_i+\tfrac{1}{2}d_i\bm{v}_i,\\
\bm{p}^{0}_i&=\bm{p}^{1}_i-d_i\bm{v}^{-}_i, & \bm{p}^{3}_i&=\bm{p}^{2}_i+d_i\bm{v}^{+}_i,
\end{aligned}
\end{equation}
and the Gaussian center follows the Catmull-Rom spline~\cite{catmullrom1974}
\begin{equation}
\label{eq::traj}
\medmuskip=2.5mu
\begin{aligned}
\bm{x}_i(t)={}&\bm{p}^{1}_i+\tfrac{1}{2}\bigl(\bm{p}^{2}_i-\bm{p}^{0}_i\bigr)u+\tfrac{1}{2}\bigl(2\bm{p}^{0}_i-5\bm{p}^{1}_i+4\bm{p}^{2}_i-\bm{p}^{3}_i\bigr)u^{2}\\
&+\tfrac{1}{2}\bigl(3\bm{p}^{1}_i-\bm{p}^{0}_i-3\bm{p}^{2}_i+\bm{p}^{3}_i\bigr)u^{3},
\end{aligned}
\end{equation}
with $u=\min\bigl(\max\bigl((t-\tau_i)/d_i+\tfrac{1}{2},0\bigr),1\bigr)$ the position of $t$ in the window.
The rasterizer of 3D Gaussian Splatting~\cite{kerbl3Dgaussians} composites the Gaussians $\bigl(\bm{x}_i(t),\bm{s}_i,\bm{q}_i,\alpha_i(t),\bm{h}_i\bigr)$ into $\hat{\bm{I}}_c(t)$.
The Gaussians are initialized with zero velocities from the depth that \mbox{\vggto}~\cite{vggt,vggtomega} predicts for the captured frames, each view scaled so that its performer falls inside the masks of the other cameras.

\noindent\textbf{Captured-frame objective.}
\method keeps our implementation of the RetimeGS objective.
The photometric loss is
\begin{equation}
\label{eq::ph}
\begin{aligned}
\mathcal{L}_{\mathrm{ph}}(\hat{\bm{I}},\bm{I})={}&(1-\lambda)\,\|\hat{\bm{I}}-\bm{I}\|_{1}+\lambda\bigl(1-\mathrm{SSIM}(\hat{\bm{I}},\bm{I})\bigr)\\
&+\lambda_{\mathrm{p}}\,\mathrm{LPIPS}(\hat{\bm{I}},\bm{I}),
\end{aligned}
\end{equation}
where $\|\cdot\|_{1}$ is the mean absolute error, SSIM~\cite{wang2004ssim} the structural similarity and LPIPS~\cite{lpips} (VGG) the perceptual distance.
A captured frame $(c,k)$ contributes
\begin{equation}
\label{eq::cap}
\mathcal{L}_{\mathrm{cap}}=\mathcal{L}_{\mathrm{ph}}\bigl(\hat{\bm{I}}_c(t_k),\bm{I}_{c,k}\bigr)+\lambda_{\mathrm{f}}\,\mathcal{L}_{\mathrm{flow}}+\lambda_{\mathrm{tr}}\,\mathcal{L}_{\mathrm{tri}}+\mathcal{L}_{\mathrm{reg}}.
\end{equation}
For each neighboring captured timestamp $t_{k'}$, the flow term $\mathcal{L}_{\mathrm{flow}}$ compares the screen-space motion $\bm{m}_i=\pi_c\bigl(\bm{x}_i(t_{k'})\bigr)-\pi_c\bigl(\bm{x}_i(t_k)\bigr)$, where $\pi_c$ projects into camera $c$, with the RAFT~\cite{raft} optical flow $\bm{f}_{k\to k'}$ from $\bm{I}_{c,k}$ to $\bm{I}_{c,k'}$:
\begin{equation}
\label{eq::flow}
\begin{aligned}
\mathcal{L}_{\mathrm{flow}}&=\frac{1}{W}\sum_{k'}\sum_{\mathcal{A}}\frac{1}{|\Omega_{\mathcal{A}}|}\sum_{\bm{y}\in\Omega_{\mathcal{A}}}\bigl\|\bm{F}_{\mathcal{A}}(\bm{y})-\bm{f}_{k\to k'}(\bm{y})\bigr\|_{1},\\
\bm{F}_{\mathcal{A}}(\bm{y})&=\frac{\sum_{i\in\mathcal{A}}w_i(\bm{y})\,\bm{m}_i}{\sum_{i\in\mathcal{A}}w_i(\bm{y})},
\end{aligned}
\end{equation}
where $\mathcal{A}$ runs over $\mathcal{S}_{k'}$, the Gaussians whose window contains $t_k$ and $t_{k'}$, and $\mathcal{E}_{k'}$, those visible at $t_k$ whose window does not reach $t_{k'}$. For these, $\bm{x}_i(t_{k'})$ is extrapolated past the window at constant velocity $\bm{v}^{+}_i$ or $\bm{v}^{-}_i$ and reaches $\bm{p}^{3}_i$ or $\bm{p}^{0}_i$ one window length beyond it, so that the flow term fits these control points.
Gaussian $i$ blends into pixel $\bm{y}$ with weight $w_i(\bm{y})$ when $\mathcal{A}$ alone is rendered for camera $c$ at $t_k$, $\Omega_{\mathcal{A}}$ holds the pixels where these weights sum to more than $0.5$, and a term with an empty $\Omega_{\mathcal{A}}$ is zero.
At an interior $t_k$, where both groups are at half opacity, the triple-rendering term $\mathcal{L}_{\mathrm{tri}}$ renders each of them at base opacity $\sigma(o_i)$ with the static Gaussians and fits each rendering to $\bm{I}_{c,k}$ by L1 inside $\bm{M}_{c,k}$.
$\mathcal{L}_{\mathrm{reg}}$ keeps opacities and scales small and ties $\bm{v}^{\pm}_i$ to $\bm{v}_i$ where a half-width exceeds $\tfrac{3}{4}\Delta t$.
As in RetimeGS, the flow weight $\lambda_{\mathrm{f}}$ decays to zero and MCMC~\cite{mcmc3dgs} relocates a fixed number of Gaussians.
Evaluated only at captured timestamps, this objective fits each group to the two captured frames that bound its interval, and its path to optical flow, but never to an image at its midpoint, where the group alone forms almost the whole performer.

\textit{Midpoint supervision} (\cref{fig::method}b) therefore fits each group at its midpoint to \textit{motion-corrected} intermediate frames (\cref{sec::ics}).
Each group then needs Gaussians for the whole performer, which \textit{performer-centered capacity} provides (\cref{sec::capacity}).
For playback within a device budget, \textit{opacity-ranked compression} keeps the most opaque Gaussians in one file (\cref{sec::package}).

\subsection{Midpoint Supervision}
\label{sec::ics}

\textit{Midpoint supervision} takes the missing images from a frame interpolator $\Phi$, which predicts the intermediate frame of camera $c$ at the midpoint of interval $k$ before training,
\begin{equation}
\label{eq::inbetween}
\tilde{\bm{I}}_{c,k}=\Phi\bigl(\bm{I}_{c,k},\bm{I}_{c,k+1}\bigr),\qquad k\in\{0,\dots,K-1\}.
\end{equation}
We use EMA-VFI~\cite{emavfi} as $\Phi$, since \method is more accurate with it than with FILM (\cref{tab::ablation}), and run it with its released weights in one pass to save time, without the test-time augmentation of its official setting (\cref{fig::method}, top).

\noindent\textbf{Motion correction.}
$\Phi$ moves each pixel along the straight path between its inputs, whereas the performer moves on curved paths, so $\tilde{\bm{I}}_{c,k}$ misplaces content on curved paths at $\tmid$.
\method therefore moves each pixel of $\tilde{\bm{I}}_{c,k}$ to the position that the captured frames of camera $c$ imply (\cref{fig::method}a, \cref{fig::motiv}c), keeping its appearance.
The content at pixel $\bm{y}$ of $\tilde{\bm{I}}_{c,k}$ lies at $\bm{y}+\bm{f}_{\tilde{I}\to j}(\bm{y})$ in $\bm{I}_{c,j}$, $j\in\{k,k+1\}$, with $\bm{f}_{\tilde{I}\to j}$ the RAFT flow from $\tilde{\bm{I}}_{c,k}$ to $\bm{I}_{c,j}$.
These positions fix only a straight path, and the second difference $\bm{a}_j=\bm{f}_{j\to j+1}+\bm{f}_{j\to j-1}$ measures the acceleration that bends it.
With constant acceleration~\cite{xu2019quadratic} over $t_{k-1},\dots,t_{k+2}$, the content lies at $\bm{y}+\bm{\delta}(\bm{y})$ at $\tmid$, where
\begin{equation}
\label{eq::mc}
\bm{\delta}=\tfrac{1}{2}\bigl(\bm{f}_{\tilde{I}\to k}+\bm{f}_{\tilde{I}\to k+1}\bigr)-\tfrac{1}{8}\,\bar{\bm{a}}
\end{equation}
and $\bar{\bm{a}}(\bm{y})$ averages whichever of $\bm{a}_k$ and $\bm{a}_{k+1}$ exist, at the positions of the content in their frames.
To guard against flow errors, $\bm{\delta}$ is zeroed where $\bm{f}_{\tilde{I}\to j}$ fails the forward-backward check, Gaussian-smoothed with standard deviation $12$ pixels and clamped at $16$ pixels; the frame resampled at $\bm{y}-\bm{\delta}(\bm{y})$ then replaces $\tilde{\bm{I}}_{c,k}$.

\noindent\textbf{Objective.}
Each iteration samples a captured frame $(c,k)$ and, independently, two intermediate frames $(c_n,k_n)$, $n\in\{1,2\}$, at two different interval midpoints, and minimizes
\begin{equation}
\label{eq::obj}
\mathcal{L}=\mathcal{L}_{\mathrm{cap}}+\frac{1}{2}\sum_{n=1}^{2}\mathcal{L}_{\mathrm{ph}}\bigl(\hat{\bm{I}}_{c_n}(\tmid[k_n]),\tilde{\bm{I}}_{c_n,k_n}\bigr),
\end{equation}
with $\mathcal{L}_{\mathrm{cap}}$ of \cref{eq::cap} for $(c,k)$.
The second term has the weight of one image, and splitting it between two frames yields a more accurate model than giving it to one (\cref{tab::ablation}).

Midpoint supervision thus adds only a photometric term: the flow and triple-rendering terms stay at the captured timestamps, where two groups meet and optical flow is defined.
The intermediate frames of interval $k$ constrain each Gaussian $i$ of $\mathcal{G}_k$ at the middle of its path, $u=\tfrac{1}{2}$, and the captured frames its ends, $\bm{p}^{1}_i$ at $t_k$ and $\bm{p}^{2}_i$ at $t_{k+1}$.

\subsection{Performer-Centered Capacity}
\label{sec::capacity}

At its midpoint, each group must form the whole performer's avatar, but the Gaussian count is fixed, and every group starts from a whole frame, background included.
\textit{Performer-centered capacity} therefore moves Gaussians from the background to the performer and keeps each window fixed to its interval.
A Gaussian belongs to the performer if its center at $\tau_i$ projects inside the masks at the captured timestamp $t_k$ with $t_k\le\tau_i<t_{k+1}$ in at least half of the cameras it projects into.

\noindent\textbf{Allocation.}
The background is initialized from four captured timestamps and spans the whole clip ($\tau_i=\tfrac{1}{2}$, \mbox{$\ell_i=r_i=1$}), and the performer from $t_0,\dots,t_{K-1}$ on a denser pixel grid that keeps nearly the same total count.
MCMC then relocates Gaussians to ones drawn with weight $\sigma(o_i)$, five times higher on the performer.

\noindent\textbf{Fixed windows.}
Unlike RetimeGS, our implementation optimizes the half-widths, which makes it more accurate on Walk, Bear and PickupDoll but lets a group extend into the neighboring intervals.
With the allocation, every group has its own Gaussians for the whole performer and need not extend.
\method therefore keeps the windows fixed.%

\subsection{Opacity-Ranked Compression}
\label{sec::package}

The interpolator runs only before training, so the Gaussians are the playback format (\cref{fig::method}c), whose size and rendering time grow with their number.
For a device budget~$B$, \textit{opacity-ranked compression} keeps the $B$ Gaussians with the highest base opacity $\sigma(o_i)$, which bounds $\alpha_i(t)$ at any~$t$, and stores them in one file.
When $B$ is known before training, \method applies this rule halfway through it, as pruning methods do before fine-tuning~\cite{fan2024lightgaussian}, and keeps $B$ Gaussians thereafter, so compression only quantizes.
The file stores the attributes at half precision, the higher-order SH coefficients in eight bits and the velocities in ten bits; a renderer only evaluates \cref{eq::topac,eq::ctrl,eq::traj} and runs the rasterizer.
\section{Experiments}
\label{sec::exp}

\Cref{sec::sota} tests whether \method matches the accuracy of interpolation between frames while rendering any viewpoint, and \cref{sec::time,sec::deploy,sec::ablation} examine its cost and components.

\subsection{Setup}
\label{sec::setup}

\noindent\textbf{Training.}
We train \method per scene for $40{,}000$ iterations, the first half at half resolution, with one configuration for all scenes; a fast setting uses $10$k.
End to end, training takes $66.9$ minutes on average on one A100 GPU (\cref{tab::timequality}).

\noindent\textbf{Evaluation.}
Stage-Capture~\cite{retimegs} provides nine performances at $22$\,fps and $1024{\times}750$ from $32$ calibrated cameras, with foreground masks.
Following RetimeGS, we train on the $17$ even frames of each $33$-frame clip ($11$\,fps) and test on the $16$ odd frames, each at an interval midpoint.
We call Walk, Bear and PickupDoll the validation scenes and the other six the test scenes.
On the ten DNA-Rendering~\cite{dnarendering} scenes used in RetimeGS, we train on $17$ of $33$ frames ($7.5$\,fps).
As in RetimeGS, foreground PSNR and SSIM~\cite{wang2004ssim} are computed inside the mask and LPIPS~\cite{lpips} with the background masked.
In \cref{fig::teaser,fig::motiv,fig::method}, the captured and held-out frames are masked with ground-truth masks, and the other images at $\tmid$ are masked without them.

\noindent\textbf{Baselines.}
RetimeGS has no public code; \rtdag is our reimplementation, with $40$k iterations (\cref{sec::time}), and \method builds on it.
Deform-GS, STGS and 4DGaussians use their default number of training iterations, and all five 4D methods start from the same \mbox{\vggto} depth.

\noindent
\textbf{The supplementary material} reports per-scene results on Stage-Capture, full results on DNA-Rendering, and comparisons at equal training time and at held-out cameras. It adds per-scene ablations, analyses of accuracy by motion, intermediate-frame errors and motion-correction variants, and compressed models on a headset. It also details the implementation of \method and of our RetimeGS reimplementation, the evaluation protocols and the baseline configurations.

\subsection{Comparison with the State of the Art}
\label{sec::sota}

\noindent\textbf{Interpolation and 4D methods.}
\Cref{tab::main} compares the accuracy at the interval midpoints of the training cameras, the only ones the interpolators render.
EMA-VFI is more accurate than the four prior 4D methods on every scene, and its mean PSNR exceeds every Stage-Capture mean reported in RetimeGS.
\method nearly matches EMA-VFI in PSNR, within $0.11$\dB on average and above it on five scenes.
Among the five 4D methods, \method has the best PSNR, SSIM and LPIPS on every scene, and its fast setting outperforms the other four.
The retrained 4DGaussians (Deform-GS$^\S$), STGS and \rtdag are less accurate than reported, but \method exceeds even the reported PSNR of RetimeGS~\cite{retimegs} on every scene.

\begin{table}[!tb]\centering\footnotesize
\setlength{\tabcolsep}{1.2pt}
\caption{\textbf{Accuracy by motion.} Foreground PSNR$\uparrow$ (dB) per bin of the larger RAFT flow magnitude from the ground truth to its two neighboring video frames (px), pooled over the performer pixels of eight cameras per scene and averaged over the nine scenes, with interior $t_k$. Renderings marked one group or $\mathcal{G}_k$ use only the Gaussians of one interval and the static ones, with the opacity of \cref{eq::topac}; at $t_k$, the renderings of the two groups are pooled. 1+0 and 3+0 (captured and intermediate images per iteration) and MC~\xmark{} (no motion correction) mark the models of \cref{tab::ablation}; corrected denotes the one-pass frames after motion correction, which \method fits. Marks as in \cref{tab::main}.}
\label{tab::motion}
\begin{tabular}{llcccccc}
\toprule
 & & \multicolumn{5}{c}{Motion (px)} & \\
\cmidrule(lr){3-7}
Method & Render & 0--2 & 2--5 & 5--10 & 10--20 & ${\geq}20$ & All\\
\midrule
\multirow{4}{*}{RetimeGS$^\dagger$} & $t_k$ & 30.06 & 30.78 & 31.00 & 31.33 & 32.64 & 31.15\\
 & $t_k$, one group & 23.94 & 25.90 & 25.82 & 26.09 & 26.63 & 25.35\\
 & $\tmid$ & 28.09 & 28.25 & 27.50 & 26.62 & 26.04 & 27.79\\
 & $\tmid$, $\mathcal{G}_k$ & 27.54 & 27.93 & 27.27 & 26.40 & 25.84 & 27.46\\
\midrule
\method, 1+0 & $\tmid$ & 29.29 & 29.25 & 28.65 & 28.33 & 28.45 & 29.30\\
\method, 3+0 & $\tmid$ & 30.33 & 29.89 & 29.18 & 28.77 & 28.75 & 29.98\\
\method, MC~\xmark & $\tmid$ & 30.72 & 30.04 & 29.11 & 28.61 & 27.82 & 29.87\\
\midrule
\multirow{4}{*}{\textbf{\method}} & $t_k$ & 32.22 & 32.44 & 32.51 & 32.79 & 33.88 & 32.91\\
 & $t_k$, one group & 27.10 & 27.57 & 27.09 & 27.09 & 27.16 & 27.33\\
 & $\tmid$ & 30.77 & 30.20 & 29.52 & 29.19 & 28.41 & 30.20\\
 & $\tmid$, $\mathcal{G}_k$ & 30.68 & 30.17 & 29.50 & 29.18 & 28.44 & 30.18\\
\midrule
EMA-VFI$^\ddagger$~\cite{emavfi} & $\tmid$ & 33.00 & 30.07 & 28.69 & 27.90 & 26.83 & 29.91\\
EMA-VFI$^\ddagger$ & one pass & 32.82 & 29.88 & 28.44 & 27.63 & 26.51 & 29.66\\
EMA-VFI$^\ddagger$ & corrected & 33.43 & 30.90 & 29.54 & 28.74 & 27.28 & 30.62\\
FILM$^\ddagger$~\cite{film} & $\tmid$ & 32.22 & 29.43 & 28.06 & 27.01 & 23.59 & 28.27\\
\bottomrule
\end{tabular}
\vspace{-1em}
\end{table}
\noindent\textbf{Accuracy by motion.}
To locate where accuracy is lost, we bin the performer pixels by motion (\cref{tab::motion}): from the captured timestamps to the interval midpoints, \rtdag and \method lose more accuracy on faster pixels.
At the midpoints, rendering only $\mathcal{G}_k$ and the static Gaussians is nearly as accurate as rendering all Gaussians, confirming that one group forms almost the whole performer.
EMA-VFI has a higher PSNR only on the slowest pixels, and \method on all faster ones, increasingly so.
On the fastest, \method leads the one-pass frames it corrects by $1.90$\dB, as do its variants without intermediate frames.
On DNA-Rendering, with its longer intervals, \method sets the state of the art between frames in PSNR: it leads all other 4D methods on every clip, and both interpolators on nine of the ten clips and on average (\cref{tab::main}).

\begin{table}[!tb]\centering\footnotesize
\setlength{\tabcolsep}{4.2pt}
\caption{\textbf{Held-out cameras.} Mean foreground PSNR$\uparrow$ (dB) over the nine scenes at four cameras excluded from training, at the interval midpoints and the captured timestamps. Baselines use the iteration count that is best at these cameras on the validation scenes.}
\label{tab::hc}
\begin{tabular}{lcc}
\toprule
Method & Midpoints$\uparrow$ & Captured$\uparrow$\\
\midrule
Deform-GS~\cite{yang2024deformable} & 21.16 & 22.94\\
STGS~\cite{li2024spacetime} & 20.32 & 22.10\\
4DGaussians~\cite{wu20244d} & 21.25 & 21.45\\
\rtdag & 21.13 & 21.82\\
\midrule
\method, fast setting & \best{24.34} & \best{24.72}\\
\textbf{\method} & \second{24.00} & \second{24.46}\\
\bottomrule
\end{tabular}
\vspace{-1em}
\end{table}
\begin{table}[!tb]\centering\footnotesize
\setlength{\tabcolsep}{5pt}
\caption{\textbf{Iterations, time and accuracy.} Foreground PSNR$\uparrow$ (dB) over the nine scenes and end-to-end training time on one A100 (min), including the \vggto initialization and, for \method, the interpolator and the motion correction; each entry is a separate run. Bold marks the $40$k runs of \cref{tab::main} and $^\star$ the fast setting.}
\label{tab::timequality}
\begin{tabular}{lcccc}
\toprule
 & \multicolumn{2}{c}{RetimeGS$^\dagger$~\cite{retimegs}} & \multicolumn{2}{c}{\method}\\
\cmidrule(lr){2-3}\cmidrule(lr){4-5}
Iter. & min$\downarrow$ & PSNR$\uparrow$ & min$\downarrow$ & PSNR$\uparrow$\\
\midrule
5k & 7.7 & 25.33 & 14.8 & 28.12\\
10k & 12.2 & 27.12 & 22.3 & 29.70$^\star$\\
20k & 20.7 & 27.89 & 37.4 & 30.48\\
25k & -- & -- & 45.0 & 30.65\\
40k & \textbf{37.5} & \textbf{28.16} & \textbf{66.9} & \textbf{30.89}\\
75k & 66.0 & 28.23 & -- & --\\
\bottomrule
\end{tabular}
\vspace{-2em}
\end{table}
\noindent\textbf{Held-out cameras.}
To test views that no interpolator renders, we hold out four cameras in separate runs (\cref{tab::hc}).
Both settings of \method have a higher mean PSNR there than the four other 4D methods.

\noindent\textbf{Qualitative comparison.}
In \cref{fig::qual}, Deform-GS and STGS smear or fragment the moving parts, and 4DGaussians over-smooths them.
\rtdag smears the eyes in \cref{fig::qual}a and the swinging sleeve in \cref{fig::qual}b, whereas \method renders the eyes and the sleeve intact.
In \cref{fig::qual}d, FILM, EMA-VFI and 4DGaussians smear the swinging hand, \rtdag duplicates it, Deform-GS and STGS blur the whole dancer, and \method renders one hand at its ground-truth position.

\subsection{Accuracy and Training Time}
\label{sec::time}

At equal iteration counts, \method is $2.58$ to $2.79$\dB more accurate than \rtdag (\cref{tab::timequality}), but its iterations render two intermediate frames besides the captured one and take longer.
In similar time, \method stays ahead: the fast setting ($22.3$ minutes) is $1.81$\dB above \rtdag at $20$k ($20.7$ minutes), and \rtdag at $75$k ($66.0$ minutes) is $2.66$\dB below \method and even below the fast setting.

\begin{table}[!tb]\centering\footnotesize
\setlength{\tabcolsep}{5.5pt}
\caption{\textbf{Compression.} The $B$ most opaque Gaussians of each model (\cref{sec::package}). Size (MB), CUDA time per $1024{\times}750$ frame on a desktop Quadro RTX 6000 (ms) and foreground PSNR$\uparrow$ (dB) are means over the nine scenes, and the frame rate of our web viewer on the desktop (Desk., fps) is for \method on Walk.}
\label{tab::deploy}
\begin{tabular}{cccccc}
\toprule
 & & \multicolumn{2}{c}{PSNR$\uparrow$} & & \\
\cmidrule(lr){3-4}
$B$ & MB$\downarrow$ & \method & RetimeGS$^\dagger$ & ms$\downarrow$ & Desk.$\uparrow$\\
\midrule
all & 80.2 & 30.83 & 28.15 & 4.62 & 300\\
800k & 52.3 & 30.84 & 28.15 & 3.42 & 310\\
400k & 25.9 & 29.40 & 28.13 & 1.89 & 409\\
200k & 12.9 & 25.74 & 26.87 & 0.97 & 567\\
100k & 6.4 & 19.90 & 22.55 & 0.55 & 756\\
\midrule
\multicolumn{6}{l}{\textit{\method trained at $B$}}\\
400k & 26.1 & 30.50 & -- & 1.87 & 416\\
200k & 13.1 & 29.94 & -- & 1.05 & 565\\
100k & 6.6 & 29.03 & -- & 0.64 & 711\\
\bottomrule
\end{tabular}
\vspace{-0.5em}
\end{table}
\begin{table}[!tb]\centering\footnotesize
\setlength{\tabcolsep}{2.6pt}
\caption{\textbf{Ablation.} Foreground PSNR$\uparrow$ (dB) and SSIM$\uparrow$ as in \cref{tab::main}; each row changes one or two settings of \method (last row) at its $40$k iterations. IF, MC, Alloc.\ and Win.\ abbreviate intermediate frames, motion correction, allocation and fixed windows. Interp.\ is the interpolator, EMA-VFI~\cite{emavfi} (EMA), FILM~\cite{film} or the average of the two captured frames (Avg., validation scenes only). Per iter.\ counts the captured and intermediate images.}
\label{tab::ablation}
\begin{tabular}{cccccc@{\hspace{6pt}}ccc@{\hspace{6pt}}c}
\toprule
IF & MC & Interp. & Per iter. & Alloc. & Win. & Val. & Test & All & SSIM\\
\midrule
\xmark & -- & -- & 1+0 & \cmark & \cmark & 30.07 & 29.59 & 29.75 & 0.869\\
\xmark & -- & -- & 3+0 & \cmark & \cmark & 30.91 & 30.52 & 30.65 & 0.888\\
\cmark & \xmark & EMA & 1+2 & \cmark & \cmark & 30.73 & 30.44 & 30.54 & 0.898\\
\cmark & \xmark & Avg. & 1+2 & \cmark & \cmark & 23.78 & -- & -- & --\\
\cmark & \xmark & FILM & 1+2 & \cmark & \cmark & 29.93 & 30.09 & 30.04 & 0.894\\
\cmark & \cmark & EMA & 1+1 & \cmark & \cmark & 31.01 & 30.53 & 30.69 & 0.896\\
\cmark & \cmark & FILM & 1+2 & \cmark & \cmark & 30.68 & 30.47 & 30.54 & 0.899\\
\cmark & \cmark & EMA & 1+2 & \cmark & \xmark & 30.78 & 30.54 & 30.62 & 0.897\\
\cmark & \cmark & EMA & 1+2 & \xmark & \cmark & 30.97 & 30.42 & 30.60 & 0.899\\
\midrule
\cmark & \cmark & EMA & 1+2 & \cmark & \cmark & \textbf{31.17} & \textbf{30.75} & \textbf{30.89} & \textbf{0.902}\\
\bottomrule
\end{tabular}
\vspace{-1em}
\end{table}

\subsection{Compression}
\label{sec::deploy}

For playback, \cref{tab::deploy} shows how much accuracy each device budget $B$ costs both methods, which share the representation and the Gaussian count.
Pruning \method after training is near-lossless down to $800$k of its $1.2$M Gaussians and keeps it above \rtdag down to $400$k, but degrades it sharply below.
Trained at the budget (\cref{sec::package}), the models of $200$k and $100$k Gaussians gain $4.20$ and $9.13$\dB over this post-hoc pruning, and the $100$k model, $6.6$\,MB, is still more accurate than the uncompressed \rtdag models.
On a desktop GPU, our web viewer renders every compressed \method model of Walk in real time at $300$ to $756$\,fps.

\subsection{Ablation}
\label{sec::ablation}

\noindent\textbf{Intermediate frames.}
\method without intermediate frames (1+0 in \cref{tab::ablation}) loses $1.14$\dB and is less accurate on every scene.
With three captured frames per iteration (3+0), the same number of images as \method, this model recovers $0.90$\dB; \method stays $0.24$\dB higher, with a higher SSIM on every scene.
In each motion bin below $20$ pixels, where the corrected frames are more accurate than 1+0, \method leads 3+0 by $0.31$ to $0.44$\dB (\cref{tab::motion}).
With averaged captured frames as targets, \method falls $6.29$\dB below 1+0 on the validation scenes.
Two intermediate frames per iteration gain $0.20$\dB over one at the same total weight.
Replacing EMA-VFI with the less accurate FILM costs $0.35$\dB, but \method stays $0.79$\dB above 1+0.

\noindent\textbf{Motion correction.}
This correction can fix only misplaced content, so we first measure misplacement.
Warped onto the ground truth by optical flow, which moves pixels but creates nothing, the interpolated frames gain $2.53$\dB on the pixels whose path bends, those whose content lies at least one pixel from the midpoint of its positions in the two captured frames.
The same warp changes the PSNR by $0.02$\dB on renderings at the captured frames, where nothing is misplaced, and by $-0.02$\dB on a blurred ground truth, whose error lies in appearance.
Where paths bend, much of the error of the interpolated frames thus lies in the position of the moving content, and motion correction, which needs no ground truth, recovers $0.99$\dB of the $2.53$\dB.
Trained on the uncorrected frames, \method loses $0.74$\dB on DNA-Rendering and $0.35$\dB on Stage-Capture, more on faster pixels, from $0.05$\dB on the slowest to $0.59$\dB on the fastest (\cref{tab::motion}); its FILM variant loses $0.50$\dB.

\noindent\textbf{Performer-centered capacity.}
Without the allocation, \method loses $0.29$\dB, and $0.27$\dB with optimized half-widths, which help \rtdag; both lose on every scene.

\noindent\textbf{Intermediate frames for other methods.}
Trained, as in prior work, on the captured and the uncorrected intermediate frames, Deform-GS gains $4.64$\dB and STGS $2.91$\dB, and 4DGaussians changes by $+0.08$\dB, but each stays below \method on every scene.
STGS so trained mirrors 2D Lifting~\cite{retimegs} with EMA-VFI in place of FILM.

\section{Conclusion}
\label{sec::conclusion}

At timestamps between captured frames, existing 4D Gaussian methods are less accurate than per-camera video frame interpolation on human performances.
In methods that make each performer Gaussian visible within only one interval, part of this gap arises at the interval midpoint: there, the interval’s Gaussians must render the performer almost on their own, yet the loss sees them only at the two captured frames that bound the interval.
\method supervises these Gaussians at the midpoint with motion-corrected intermediate frames and gives each interval its own Gaussians for the whole performer.
Since the interpolator is needed only for training, \method renders any viewpoint in real time on a desktop GPU without it.
On Stage-Capture, it is the most accurate of five 4D methods at the captured cameras and, on average, at held-out cameras, and nearly matches per-camera interpolation in PSNR.
On DNA-Rendering, its mean PSNR is higher than those of both interpolators and the four other 4D methods.

\noindent\textbf{Acknowledgements.}
This work was supported by the U.S. National Science Foundation under Grant No.~2316400.
The authors also acknowledge the South Dakota State University High Performance Computing (SDSU HPC) team for providing access to and support for the university's high-performance computing resources.

{
    \small
    \bibliographystyle{ieeenat_fullname}
    \bibliography{reference}
}

\clearpage
\raggedbottom
\maketitlesupplementary
\appendix
\renewcommand{\thetable}{A\arabic{table}}
\renewcommand{\thefigure}{A\arabic{figure}}
\renewcommand{\thealgorithm}{A\arabic{algorithm}}
\renewcommand{\theequation}{A\arabic{equation}}
\setcounter{table}{0}
\setcounter{figure}{0}
\setcounter{equation}{0}

This supplement first gives further comparisons: per scene, on DNA-Rendering, against the reported numbers, with other methods trained on intermediate frames, at equal training time and at held-out cameras.
It then analyzes \method, including the ablation per scene, the errors of the interpolated frames and the variants of motion correction, reports the compressed models on a headset, lists the implementation details with pseudocode, describes our implementation of RetimeGS, and gives the protocol and the configuration of every baseline.
Numbers without the letter A refer to the sections, figures, tables and equations of the main paper.

\section{Additional Comparisons}
\label{sec::supp_comp}

\begin{table*}[!tb]\centering\footnotesize
\setlength{\tabcolsep}{3.2pt}
\caption{\textbf{Per-scene SSIM and LPIPS on Stage-Capture.} Foreground SSIM$\uparrow$ and masked LPIPS$\downarrow$ on AlexNet and VGG of the 2D frame interpolation and retrained rows of \cref{tab::main} and of \method with and without intermediate frames (\cref{tab::ablation}). RetimeGS$^\dagger$ without the control-point flow comes from the earlier code of \cref{tab::retime_dev} at $20$k iterations, with LPIPS on VGG only and its PSNR$\uparrow$ (dB) in the last block. Marks as in \cref{tab::main}.}
\label{tab::scenes}
\begin{tabular}{lcccccccccc}
\toprule
Method & Walk & Bear & PickD. & Doll & NewUn. & OpenC. & PassD. & PutC. & Stretch & All\\
\midrule
\multicolumn{11}{l}{\textit{SSIM$\uparrow$}}\\
Deform-GS~\cite{yang2024deformable} & 0.713 & 0.793 & 0.787 & 0.776 & 0.782 & 0.852 & 0.737 & 0.833 & 0.749 & 0.780\\
STGS~\cite{li2024spacetime} & 0.717 & 0.790 & 0.769 & 0.785 & 0.796 & 0.833 & 0.754 & 0.825 & 0.771 & 0.782\\
4DGaussians~\cite{wu20244d} & 0.796 & 0.841 & 0.817 & 0.829 & 0.816 & 0.860 & 0.793 & 0.861 & 0.826 & 0.827\\
RetimeGS$^\dagger$, no control-point flow & 0.859 & 0.844 & 0.825 & 0.849 & 0.828 & 0.847 & 0.810 & 0.858 & 0.861 & 0.842\\
RetimeGS$^\dagger$~\cite{retimegs} & 0.870 & 0.851 & 0.837 & 0.855 & 0.834 & 0.855 & 0.821 & 0.865 & 0.873 & 0.851\\
\method, no intermediate frames & 0.886 & 0.873 & 0.857 & 0.879 & 0.845 & 0.871 & 0.836 & 0.881 & 0.891 & 0.869\\
\textbf{\method} & 0.914 & 0.896 & 0.903 & 0.902 & 0.878 & 0.910 & 0.877 & 0.914 & 0.921 & 0.902\\
EMA-VFI$^\ddagger$~\cite{emavfi} & 0.910 & 0.917 & 0.930 & 0.900 & 0.902 & 0.940 & 0.903 & 0.932 & 0.928 & 0.918\\
FILM$^\ddagger$~\cite{film} & 0.897 & 0.905 & 0.910 & 0.886 & 0.895 & 0.936 & 0.892 & 0.931 & 0.911 & 0.907\\
\midrule
\multicolumn{11}{l}{\textit{LPIPS$\downarrow$ on AlexNet}}\\
Deform-GS & 0.0435 & 0.0499 & 0.0594 & 0.0391 & 0.0518 & 0.0336 & 0.0964 & 0.0228 & 0.0497 & 0.0496\\
STGS & 0.0483 & 0.0620 & 0.0740 & 0.0480 & 0.0628 & 0.0446 & 0.1055 & 0.0365 & 0.0553 & 0.0597\\
4DGaussians & 0.0332 & 0.0467 & 0.0547 & 0.0368 & 0.0544 & 0.0364 & 0.0828 & 0.0275 & 0.0377 & 0.0456\\
RetimeGS$^\dagger$ & 0.0169 & 0.0421 & 0.0416 & 0.0321 & 0.0470 & 0.0342 & 0.0652 & 0.0254 & 0.0238 & 0.0365\\
\method, no intermediate frames & 0.0141 & 0.0380 & 0.0343 & 0.0260 & 0.0419 & 0.0283 & 0.0569 & 0.0212 & 0.0188 & 0.0311\\
\textbf{\method} & 0.0108 & 0.0316 & 0.0223 & 0.0212 & 0.0327 & 0.0193 & 0.0420 & 0.0153 & 0.0147 & 0.0233\\
EMA-VFI$^\ddagger$ & 0.0075 & 0.0115 & 0.0128 & 0.0120 & 0.0121 & 0.0072 & 0.0209 & 0.0054 & 0.0114 & 0.0112\\
FILM$^\ddagger$ & 0.0061 & 0.0097 & 0.0111 & 0.0108 & 0.0081 & 0.0042 & 0.0173 & 0.0032 & 0.0116 & 0.0091\\
\midrule
\multicolumn{11}{l}{\textit{LPIPS$\downarrow$ on VGG}}\\
Deform-GS & 0.0600 & 0.0663 & 0.0842 & 0.0589 & 0.0710 & 0.0494 & 0.1246 & 0.0390 & 0.0668 & 0.0689\\
STGS & 0.0649 & 0.0810 & 0.0973 & 0.0706 & 0.0823 & 0.0634 & 0.1319 & 0.0530 & 0.0721 & 0.0796\\
4DGaussians & 0.0501 & 0.0652 & 0.0819 & 0.0576 & 0.0740 & 0.0546 & 0.1137 & 0.0448 & 0.0565 & 0.0665\\
RetimeGS$^\dagger$, no control-point flow & 0.0351 & 0.0620 & 0.0719 & 0.0530 & 0.0696 & 0.0561 & 0.1009 & 0.0448 & 0.0466 & 0.0600\\
RetimeGS$^\dagger$ & 0.0327 & 0.0599 & 0.0674 & 0.0511 & 0.0673 & 0.0531 & 0.0958 & 0.0427 & 0.0432 & 0.0570\\
\method, no intermediate frames & 0.0302 & 0.0560 & 0.0611 & 0.0462 & 0.0633 & 0.0485 & 0.0896 & 0.0394 & 0.0391 & 0.0526\\
\textbf{\method} & 0.0247 & 0.0456 & 0.0463 & 0.0388 & 0.0501 & 0.0366 & 0.0703 & 0.0309 & 0.0318 & 0.0417\\
EMA-VFI$^\ddagger$ & 0.0174 & 0.0216 & 0.0302 & 0.0241 & 0.0237 & 0.0168 & 0.0411 & 0.0140 & 0.0230 & 0.0235\\
FILM$^\ddagger$ & 0.0137 & 0.0183 & 0.0263 & 0.0206 & 0.0185 & 0.0122 & 0.0335 & 0.0100 & 0.0204 & 0.0193\\
\midrule
\multicolumn{11}{l}{\textit{PSNR$\uparrow$}}\\
RetimeGS$^\dagger$, no control-point flow & 28.12 & 27.99 & 26.87 & 26.35 & 28.92 & 28.24 & 27.45 & 28.32 & 27.26 & 27.73\\
\bottomrule
\end{tabular}
\end{table*}
\makeatletter\setlength{\@dblfptop}{0pt}\setlength{\@dblfpbot}{0pt plus 1fil}\setlength{\@fptop}{0pt}\setlength{\@fpsep}{\floatsep}\setlength{\@fpbot}{0pt plus 1fil}\makeatother
\begin{figure*}[p]
\centering
\definecolor{qOurs}{HTML}{1D6AA8}\definecolor{qRt}{HTML}{C8592A}\definecolor{qGrey}{HTML}{6F7782}\definecolor{qSub}{HTML}{6B7280}\definecolor{qRule}{HTML}{C9CED4}%
\newcommand{\qgroup}[2]{\parbox[b]{#1}{\centering\textcolor{qSub}{#2}\\[-4.60bp]\textcolor{qRule}{\rule{#1}{0.4bp}}}}%
\newcommand{\qlab}[2]{\parbox[b]{#1}{\centering #2\\[-4.60bp]\rule{0pt}{0.4bp}}}%
\newcommand{\qrow}[1]{\rotatebox{90}{\makebox[96.30bp][c]{\rule[-1.60bp]{0pt}{6.80bp}#1}}\hspace{1.40bp}}%
{\scriptsize\setlength{\tabcolsep}{0pt}\renewcommand{\arraystretch}{0}%
\begin{tabular}{@{}r@{}}
\rule{0pt}{7bp}\qlab{50.50bp}{\raisebox{-0.6bp}{\includegraphics{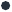}}\,$t_k$\ \raisebox{-0.6bp}{\includegraphics{qual/sym_cap.pdf}}\,$t_{k+1}$}\hspace{1.80bp}\qgroup{102.80bp}{2D, captured cameras only}\hspace{6.40bp}\qgroup{259.70bp}{4D Gaussian methods}\hspace{1.80bp}\qlab{50.50bp}{\raisebox{-0.6bp}{\includegraphics{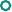}}\,$\tmid$}\\[0.50bp]
\rule[-2bp]{0pt}{7bp}\makebox[50.50bp][c]{\textcolor{qSub}{\textit{overlay}}}\hspace{1.80bp}\makebox[50.50bp][c]{FILM}\hspace{1.80bp}\makebox[50.50bp][c]{EMA-VFI}\hspace{6.40bp}\makebox[50.50bp][c]{Deform-GS}\hspace{1.80bp}\makebox[50.50bp][c]{STGS}\hspace{1.80bp}\makebox[50.50bp][c]{4DGaussians}\hspace{1.80bp}\makebox[50.50bp][c]{\textcolor{qRt}{RetimeGS$^\dagger$}}\hspace{1.80bp}\makebox[50.50bp][c]{\textcolor{qOurs}{\textbf{\method}}}\hspace{1.80bp}\makebox[50.50bp][c]{\textcolor{qGrey}{GT}}\\[-0.50bp]
\qrow{Walk}\includegraphics{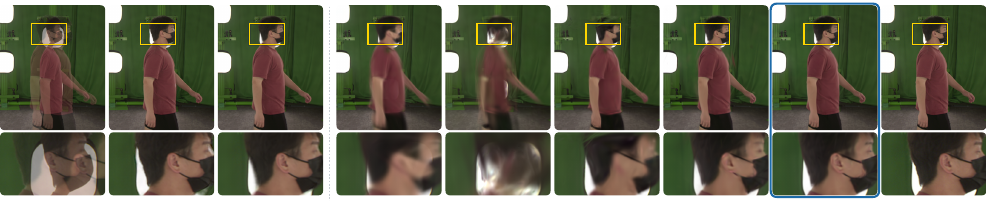}\\
\rule{0pt}{6.00bp}\hspace{8.20bp}\makebox[50.50bp][c]{}\hspace{1.80bp}\makebox[50.50bp][c]{28.56}\hspace{1.80bp}\makebox[50.50bp][c]{31.64}\raisebox{-5.23bp}{\includegraphics{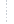}}\makebox[50.50bp][c]{21.70}\hspace{1.80bp}\makebox[50.50bp][c]{18.36}\hspace{1.80bp}\makebox[50.50bp][c]{27.73}\hspace{1.80bp}\makebox[50.50bp][c]{28.92}\hspace{1.80bp}\makebox[50.50bp][c]{\textcolor{qOurs}{\textbf{32.77}}}\hspace{1.80bp}\makebox[50.50bp][c]{}\\[0bp]
\qrow{PickupDoll}\includegraphics{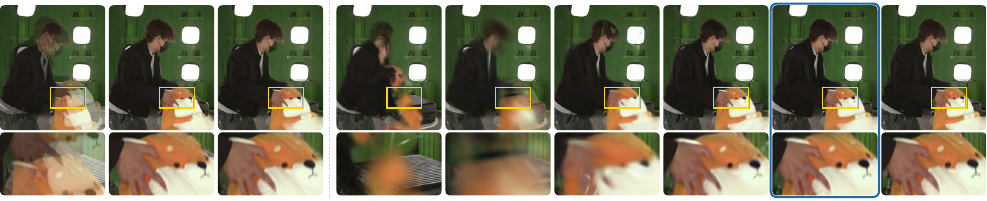}\\
\rule{0pt}{6.00bp}\hspace{8.20bp}\makebox[50.50bp][c]{}\hspace{1.80bp}\makebox[50.50bp][c]{24.74}\hspace{1.80bp}\makebox[50.50bp][c]{28.78}\raisebox{-5.23bp}{\includegraphics{qual/supp_sep.pdf}}\makebox[50.50bp][c]{12.48}\hspace{1.80bp}\makebox[50.50bp][c]{16.32}\hspace{1.80bp}\makebox[50.50bp][c]{26.84}\hspace{1.80bp}\makebox[50.50bp][c]{29.59}\hspace{1.80bp}\makebox[50.50bp][c]{\textcolor{qOurs}{\textbf{30.97}}}\hspace{1.80bp}\makebox[50.50bp][c]{}\\[0bp]
\qrow{Stretch}\includegraphics{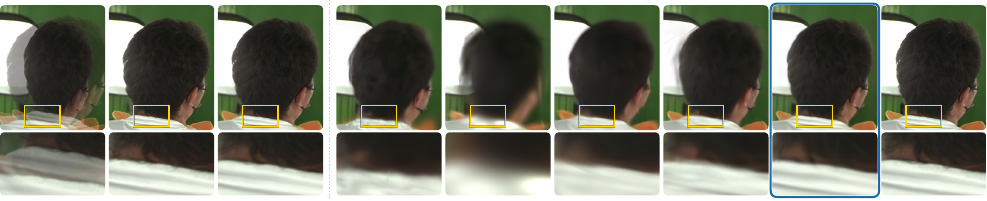}\\
\rule{0pt}{6.00bp}\hspace{8.20bp}\makebox[50.50bp][c]{}\hspace{1.80bp}\makebox[50.50bp][c]{26.63}\hspace{1.80bp}\makebox[50.50bp][c]{28.55}\raisebox{-5.23bp}{\includegraphics{qual/supp_sep.pdf}}\makebox[50.50bp][c]{18.79}\hspace{1.80bp}\makebox[50.50bp][c]{21.91}\hspace{1.80bp}\makebox[50.50bp][c]{25.84}\hspace{1.80bp}\makebox[50.50bp][c]{27.21}\hspace{1.80bp}\makebox[50.50bp][c]{\textcolor{qOurs}{\textbf{30.08}}}\hspace{1.80bp}\makebox[50.50bp][c]{}\\[0bp]
\qrow{Doll}\includegraphics{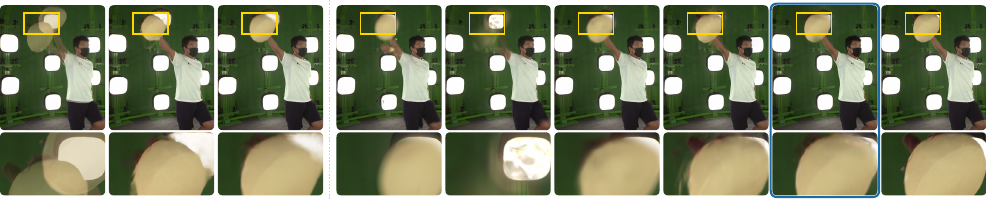}\\
\rule{0pt}{6.00bp}\hspace{8.20bp}\makebox[50.50bp][c]{}\hspace{1.80bp}\makebox[50.50bp][c]{21.38}\hspace{1.80bp}\makebox[50.50bp][c]{25.12}\raisebox{-5.23bp}{\includegraphics{qual/supp_sep.pdf}}\makebox[50.50bp][c]{18.12}\hspace{1.80bp}\makebox[50.50bp][c]{16.65}\hspace{1.80bp}\makebox[50.50bp][c]{24.90}\hspace{1.80bp}\makebox[50.50bp][c]{27.32}\hspace{1.80bp}\makebox[50.50bp][c]{\textcolor{qOurs}{\textbf{28.49}}}\hspace{1.80bp}\makebox[50.50bp][c]{}\\[0bp]
\qrow{PassDoll}\includegraphics{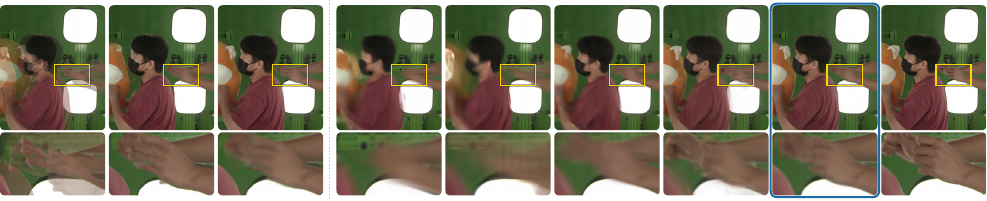}\\
\rule{0pt}{6.00bp}\hspace{8.20bp}\makebox[50.50bp][c]{}\hspace{1.80bp}\makebox[50.50bp][c]{26.84}\hspace{1.80bp}\makebox[50.50bp][c]{29.08}\includegraphics{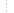}\makebox[50.50bp][c]{22.75}\hspace{1.80bp}\makebox[50.50bp][c]{23.33}\hspace{1.80bp}\makebox[50.50bp][c]{27.78}\hspace{1.80bp}\makebox[50.50bp][c]{28.15}\hspace{1.80bp}\makebox[50.50bp][c]{\textcolor{qOurs}{\textbf{29.98}}}\hspace{1.80bp}\makebox[50.50bp][c]{}
\end{tabular}}
\caption{\textbf{Qualitative comparison on all nine scenes.} Columns and crop as in \cref{fig::qual}; the gold box, enlarged three times below, is the region with the most moving edges in the ground truth, and the number under an image is its foreground PSNR (dB), bold for \method. The scenes are in decreasing order of the share of performer pixels that move by $20$ pixels or more. The image of a scene has the median PSNR of \method among the quarter of its images with the most pixels moving by $20$ pixels or more, or, where fewer than a quarter have such pixels (OpenCase and PutComputer), among all that do. If that image appears in \cref{fig::qual}, the next more accurate one replaces it. \method ranges from $28.49$ to $32.88$\dB over the nine images.}
\label{fig::supp_qual}
\end{figure*}
\begin{figure*}[p]
\centering
\definecolor{qOurs}{HTML}{1D6AA8}\definecolor{qRt}{HTML}{C8592A}\definecolor{qGrey}{HTML}{6F7782}\definecolor{qSub}{HTML}{6B7280}\definecolor{qRule}{HTML}{C9CED4}%
\newcommand{\qgroup}[2]{\parbox[b]{#1}{\centering\textcolor{qSub}{#2}\\[-4.60bp]\textcolor{qRule}{\rule{#1}{0.4bp}}}}%
\newcommand{\qlab}[2]{\parbox[b]{#1}{\centering #2\\[-4.60bp]\rule{0pt}{0.4bp}}}%
\newcommand{\qrow}[1]{\rotatebox{90}{\makebox[96.30bp][c]{\rule[-1.60bp]{0pt}{6.80bp}#1}}\hspace{1.40bp}}%
{\scriptsize\setlength{\tabcolsep}{0pt}\renewcommand{\arraystretch}{0}%
\begin{tabular}{@{}r@{}}
\rule{0pt}{7bp}\qlab{50.50bp}{\raisebox{-0.6bp}{\includegraphics{qual/sym_cap.pdf}}\,$t_k$\ \raisebox{-0.6bp}{\includegraphics{qual/sym_cap.pdf}}\,$t_{k+1}$}\hspace{1.80bp}\qgroup{102.80bp}{2D, captured cameras only}\hspace{6.40bp}\qgroup{259.70bp}{4D Gaussian methods}\hspace{1.80bp}\qlab{50.50bp}{\raisebox{-0.6bp}{\includegraphics{qual/sym_mid.pdf}}\,$\tmid$}\\[0.50bp]
\rule[-2bp]{0pt}{7bp}\makebox[50.50bp][c]{\textcolor{qSub}{\textit{overlay}}}\hspace{1.80bp}\makebox[50.50bp][c]{FILM}\hspace{1.80bp}\makebox[50.50bp][c]{EMA-VFI}\hspace{6.40bp}\makebox[50.50bp][c]{Deform-GS}\hspace{1.80bp}\makebox[50.50bp][c]{STGS}\hspace{1.80bp}\makebox[50.50bp][c]{4DGaussians}\hspace{1.80bp}\makebox[50.50bp][c]{\textcolor{qRt}{RetimeGS$^\dagger$}}\hspace{1.80bp}\makebox[50.50bp][c]{\textcolor{qOurs}{\textbf{\method}}}\hspace{1.80bp}\makebox[50.50bp][c]{\textcolor{qGrey}{GT}}\\[-0.50bp]
\qrow{Bear}\includegraphics{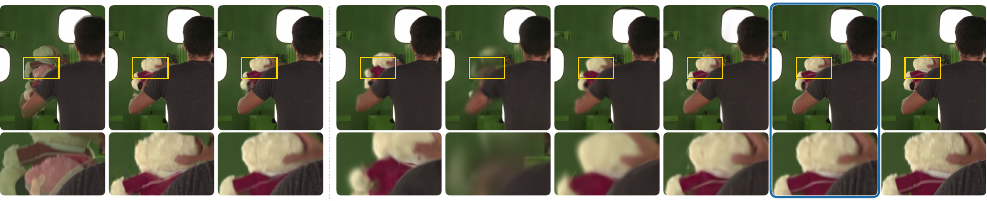}\\
\rule{0pt}{6.00bp}\hspace{8.20bp}\makebox[50.50bp][c]{}\hspace{1.80bp}\makebox[50.50bp][c]{26.49}\hspace{1.80bp}\makebox[50.50bp][c]{28.42}\raisebox{-5.23bp}{\includegraphics{qual/supp_sep.pdf}}\makebox[50.50bp][c]{19.40}\hspace{1.80bp}\makebox[50.50bp][c]{19.55}\hspace{1.80bp}\makebox[50.50bp][c]{26.49}\hspace{1.80bp}\makebox[50.50bp][c]{26.62}\hspace{1.80bp}\makebox[50.50bp][c]{\textcolor{qOurs}{\textbf{29.54}}}\hspace{1.80bp}\makebox[50.50bp][c]{}\\[0bp]
\qrow{OpenCase}\includegraphics{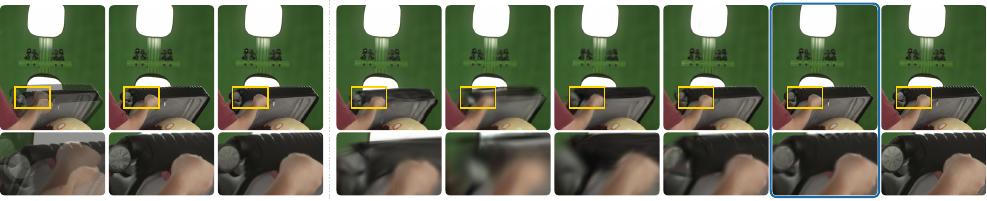}\\
\rule{0pt}{6.00bp}\hspace{8.20bp}\makebox[50.50bp][c]{}\hspace{1.80bp}\makebox[50.50bp][c]{31.43}\hspace{1.80bp}\makebox[50.50bp][c]{32.92}\raisebox{-5.23bp}{\includegraphics{qual/supp_sep.pdf}}\makebox[50.50bp][c]{20.82}\hspace{1.80bp}\makebox[50.50bp][c]{23.92}\hspace{1.80bp}\makebox[50.50bp][c]{27.40}\hspace{1.80bp}\makebox[50.50bp][c]{28.46}\hspace{1.80bp}\makebox[50.50bp][c]{\textcolor{qOurs}{\textbf{31.17}}}\hspace{1.80bp}\makebox[50.50bp][c]{}\\[0bp]
\qrow{NewUndress}\includegraphics{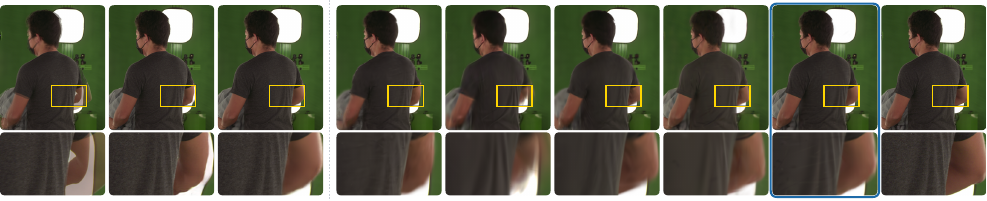}\\
\rule{0pt}{6.00bp}\hspace{8.20bp}\makebox[50.50bp][c]{}\hspace{1.80bp}\makebox[50.50bp][c]{26.69}\hspace{1.80bp}\makebox[50.50bp][c]{30.58}\raisebox{-5.23bp}{\includegraphics{qual/supp_sep.pdf}}\makebox[50.50bp][c]{25.93}\hspace{1.80bp}\makebox[50.50bp][c]{24.78}\hspace{1.80bp}\makebox[50.50bp][c]{28.27}\hspace{1.80bp}\makebox[50.50bp][c]{27.09}\hspace{1.80bp}\makebox[50.50bp][c]{\textcolor{qOurs}{\textbf{30.64}}}\hspace{1.80bp}\makebox[50.50bp][c]{}\\[0bp]
\qrow{PutComputer}\includegraphics{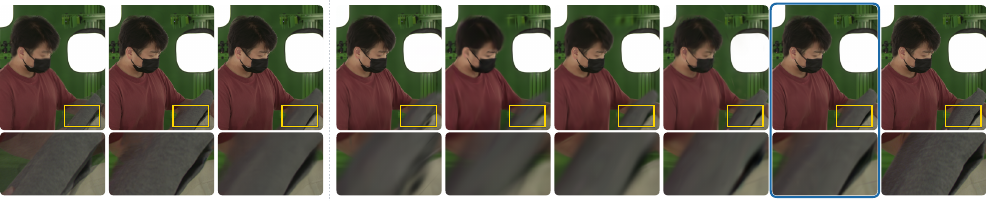}\\
\rule{0pt}{6.00bp}\hspace{8.20bp}\makebox[50.50bp][c]{}\hspace{1.80bp}\makebox[50.50bp][c]{32.14}\hspace{1.80bp}\makebox[50.50bp][c]{32.69}\includegraphics{qual/supp_sep_end.pdf}\makebox[50.50bp][c]{28.04}\hspace{1.80bp}\makebox[50.50bp][c]{28.61}\hspace{1.80bp}\makebox[50.50bp][c]{30.97}\hspace{1.80bp}\makebox[50.50bp][c]{30.51}\hspace{1.80bp}\makebox[50.50bp][c]{\textcolor{qOurs}{\textbf{32.88}}}\hspace{1.80bp}\makebox[50.50bp][c]{}
\end{tabular}}
\caption{\textbf{Qualitative comparison on all nine scenes (continued from \cref{fig::supp_qual}).} The last four scenes follow in the same order and with the same rules.}
\label{fig::supp_qual_b}
\end{figure*}

\paragraph{Per-scene SSIM and LPIPS.}
\Cref{tab::scenes} gives both measures per scene.
\method has the highest SSIM and the lowest LPIPS of the five 4D methods on every scene, and EMA-VFI and FILM are ahead of it in LPIPS on every scene and in SSIM on seven and six of the nine, respectively.
\method without intermediate frames (1+0 in \cref{tab::ablation}) is ahead of \rtdag and behind \method in both measures on every scene.
\Cref{tab::scenes} adds \rtdag without the control-point flow.
This part of $\mathcal{L}_{\mathrm{flow}}$ in \cref{eq::flow} fits the outer control points $\bm{p}^{0}_i$ and $\bm{p}^{3}_i$ to optical flow, as RetimeGS describes (\cref{tab::retime_spec}).
At $20$k iterations, \rtdag without it, trained with an earlier version of the code, has a lower mean PSNR than with it (\cref{tab::timequality}), $27.73$ against $27.89$\dB, but a slightly higher SSIM, $0.842$ against $0.841$, and a lower LPIPS on VGG, $0.0600$ against $0.0614$.
\method is ahead of both in all three measures.

\paragraph{Qualitative comparison on all scenes.}
Unlike \cref{fig::qual}, whose images are selected to show visible differences, \cref{fig::supp_qual,fig::supp_qual_b} show one image of every scene, chosen by a fixed rule.
\method has the highest PSNR among the 4D methods in each of the nine images, and both interpolators are above it only on the image of OpenCase.
Deform-GS and STGS blur the moving parts in most rows, and 4DGaussians renders them smoother than \rtdag and \method in most rows.
Every method leaves some detail soft: on NewUndress in \cref{fig::qual}b, neither interpolator nor any of the five 4D methods renders the hand that holds the shirt sharply, and all five 4D methods render the folds of the shirt softer than the ground truth.

\begin{table*}[!tb]\centering\footnotesize
\setlength{\tabcolsep}{3.2pt}
\caption{\textbf{DNA-Rendering.} Foreground PSNR$\uparrow$ (dB), SSIM$\uparrow$ and masked LPIPS$\downarrow$ (VGG) at the interval midpoints of the ten clips, named by their DNA-Rendering IDs, with training frames at $7.5$\,fps, and the end-to-end time (min) of \rtdag and \method on one A100. $^\ddagger$ marks interpolated frames scored as images, those of EMA-VFI in its official setting and those of SGM-VFI, VFIMamba and BiM-VFI as in \cref{tab::vfi}. \method, MC~\xmark{} is trained on the uncorrected intermediate frames.}
\label{tab::dna}
\begin{tabular}{lccccccccccc}
\toprule
Method & 0008\_01 & 0013\_01 & 0034\_04 & 0102\_02 & 0121\_02 & 0147\_04 & 0174\_09 & 0188\_02 & 0206\_04 & 0219\_07 & Mean\\
\midrule
\multicolumn{12}{l}{\textit{PSNR$\uparrow$}}\\
FILM$^\ddagger$~\cite{film} & 26.33 & 21.83 & 19.00 & 27.99 & 22.18 & 34.55 & 20.65 & 17.89 & 21.60 & 28.97 & 24.10\\
EMA-VFI$^\ddagger$~\cite{emavfi} & 26.82 & 22.49 & 19.51 & 28.27 & 22.69 & 34.93 & 21.31 & 18.61 & 22.35 & 29.32 & 24.63\\
SGM-VFI$^\ddagger$~\cite{sgmvfi} & 26.59 & 22.17 & 19.16 & 28.15 & 22.02 & 34.65 & 20.76 & 18.22 & 22.10 & 29.09 & 24.29\\
VFIMamba$^\ddagger$~\cite{vfimamba} & 26.80 & 22.32 & 19.38 & 28.28 & 22.21 & 34.92 & 21.95 & 18.40 & 22.28 & 29.29 & 24.58\\
BiM-VFI$^\ddagger$~\cite{bimvfi} & 26.54 & 22.10 & 19.09 & 27.99 & 22.27 & 34.34 & 20.62 & 18.06 & 21.86 & 28.90 & 24.18\\
Deform-GS~\cite{yang2024deformable} & 20.95 & 17.53 & 16.29 & 21.04 & 17.36 & 27.19 & 17.99 & 14.61 & 16.82 & 21.34 & 19.11\\
STGS~\cite{li2024spacetime} & 21.43 & 18.54 & 17.16 & 23.20 & 18.48 & 27.06 & 18.29 & 16.06 & 17.90 & 23.29 & 20.14\\
4DGaussians~\cite{wu20244d} & 24.47 & 20.28 & 19.45 & 26.56 & 21.41 & 29.19 & 20.06 & 18.60 & 21.63 & 25.38 & 22.70\\
RetimeGS$^\dagger$ & 25.70 & 21.77 & 19.48 & 26.81 & 22.62 & 27.29 & 20.94 & 18.81 & 22.20 & 26.60 & 23.22\\
\method, MC~\xmark & 26.58 & 22.78 & 19.91 & 28.48 & 22.98 & 32.02 & 21.65 & 19.19 & 22.96 & 28.61 & 24.52\\
\textbf{\method} & 27.01 & 23.66 & 20.45 & 29.74 & 23.50 & 32.18 & 22.35 & 20.54 & 23.61 & 29.55 & 25.26\\
\midrule
\multicolumn{12}{l}{\textit{SSIM$\uparrow$}}\\
FILM$^\ddagger$ & 0.846 & 0.760 & 0.637 & 0.937 & 0.845 & 0.967 & 0.784 & 0.476 & 0.720 & 0.874 & 0.784\\
EMA-VFI$^\ddagger$ & 0.855 & 0.778 & 0.649 & 0.929 & 0.850 & 0.968 & 0.788 & 0.506 & 0.747 & 0.878 & 0.795\\
SGM-VFI$^\ddagger$ & 0.857 & 0.774 & 0.644 & 0.941 & 0.851 & 0.969 & 0.787 & 0.496 & 0.742 & 0.879 & 0.794\\
VFIMamba$^\ddagger$ & 0.864 & 0.783 & 0.652 & 0.943 & 0.858 & 0.970 & 0.796 & 0.505 & 0.750 & 0.883 & 0.800\\
BiM-VFI$^\ddagger$ & 0.851 & 0.773 & 0.638 & 0.938 & 0.849 & 0.966 & 0.783 & 0.484 & 0.735 & 0.874 & 0.789\\
Deform-GS & 0.670 & 0.581 & 0.468 & 0.810 & 0.663 & 0.882 & 0.546 & 0.304 & 0.523 & 0.665 & 0.611\\
STGS & 0.708 & 0.629 & 0.506 & 0.838 & 0.703 & 0.860 & 0.565 & 0.380 & 0.575 & 0.730 & 0.649\\
4DGaussians & 0.748 & 0.675 & 0.608 & 0.894 & 0.772 & 0.889 & 0.720 & 0.492 & 0.699 & 0.786 & 0.728\\
RetimeGS$^\dagger$ & 0.808 & 0.742 & 0.637 & 0.906 & 0.825 & 0.868 & 0.761 & 0.515 & 0.729 & 0.837 & 0.763\\
\method, MC~\xmark & 0.852 & 0.784 & 0.675 & 0.936 & 0.866 & 0.938 & 0.809 & 0.549 & 0.766 & 0.880 & 0.806\\
\textbf{\method} & 0.865 & 0.808 & 0.708 & 0.946 & 0.885 & 0.940 & 0.836 & 0.638 & 0.789 & 0.898 & 0.831\\
\midrule
\multicolumn{12}{l}{\textit{LPIPS$\downarrow$ on VGG}}\\
FILM$^\ddagger$ & 0.0173 & 0.0166 & 0.0107 & 0.0085 & 0.0145 & 0.0017 & 0.0088 & 0.0187 & 0.0160 & 0.0048 & 0.0117\\
EMA-VFI$^\ddagger$ & 0.0199 & 0.0184 & 0.0115 & 0.0099 & 0.0154 & 0.0020 & 0.0098 & 0.0212 & 0.0186 & 0.0055 & 0.0132\\
SGM-VFI$^\ddagger$ & 0.0204 & 0.0190 & 0.0120 & 0.0102 & 0.0163 & 0.0019 & 0.0097 & 0.0214 & 0.0189 & 0.0055 & 0.0135\\
VFIMamba$^\ddagger$ & 0.0195 & 0.0189 & 0.0114 & 0.0095 & 0.0159 & 0.0019 & 0.0095 & 0.0210 & 0.0186 & 0.0054 & 0.0132\\
BiM-VFI$^\ddagger$ & 0.0181 & 0.0162 & 0.0110 & 0.0094 & 0.0151 & 0.0019 & 0.0090 & 0.0191 & 0.0161 & 0.0050 & 0.0121\\
Deform-GS & 0.0467 & 0.0395 & 0.0241 & 0.0304 & 0.0358 & 0.0071 & 0.0211 & 0.0434 & 0.0370 & 0.0172 & 0.0302\\
STGS & 0.0506 & 0.0398 & 0.0281 & 0.0340 & 0.0378 & 0.0123 & 0.0323 & 0.0453 & 0.0432 & 0.0194 & 0.0343\\
4DGaussians & 0.0442 & 0.0337 & 0.0200 & 0.0247 & 0.0295 & 0.0092 & 0.0212 & 0.0335 & 0.0288 & 0.0151 & 0.0260\\
RetimeGS$^\dagger$ & 0.0313 & 0.0230 & 0.0139 & 0.0205 & 0.0207 & 0.0100 & 0.0156 & 0.0229 & 0.0217 & 0.0107 & 0.0190\\
\method, MC~\xmark & 0.0245 & 0.0196 & 0.0111 & 0.0131 & 0.0164 & 0.0049 & 0.0111 & 0.0200 & 0.0189 & 0.0075 & 0.0147\\
\textbf{\method} & 0.0237 & 0.0185 & 0.0102 & 0.0123 & 0.0155 & 0.0048 & 0.0103 & 0.0175 & 0.0180 & 0.0070 & 0.0138\\
\midrule
\multicolumn{12}{l}{\textit{End-to-end time (min)}}\\
RetimeGS$^\dagger$ & 66.3 & 73.6 & 75.4 & 72.2 & 72.3 & 71.3 & 70.9 & 71.9 & 70.7 & 73.1 & 71.8\\
\textbf{\method} & 98.9 & 102.8 & 103.2 & 99.9 & 98.8 & 105.9 & 102.4 & 97.7 & 98.5 & 102.2 & 101.0\\
\bottomrule
\end{tabular}
\end{table*}

\paragraph{DNA-Rendering.}
RetimeGS evaluates ten clips of DNA-Rendering~\cite{dnarendering} only qualitatively, trained on all of their $17$ frames ($15$\,fps).
For a quantitative evaluation, we take for each clip the $33$ frames that end at the last of these, from $32$ of the $48$ cameras in its three rings of $16$ (two at each azimuth), undistorted and with the color calibration of the release applied, at $857{\times}1024$, and the foreground masks of the release.
The $33$ frames start at frame $35$ for 0008\_01, $42$ for 0206\_04, $59$ for 0219\_07 and $117$ for the others.
We then apply the protocol of Stage-Capture, here at $7.5$\,fps, to the images resampled to $1024{\times}1224$, at which all methods run and are scored.
No design choice of \method was made on these clips, and each method was trained once per clip in the configuration of \cref{tab::main}.
\Cref{fig::teaser,fig::method} show a separate run of \method in this configuration, trained on every frame from $42$ to $58$ of 0206\_04 ($15$\,fps), as RetimeGS trains on its clips.
\method has the highest PSNR and SSIM and the lowest LPIPS of the five 4D methods on every clip (\cref{tab::dna}), and \rtdag is next in mean PSNR, $23.22$ against $25.26$\dB.
In PSNR, \method sets the state of the art between frames on these clips: unlike on Stage-Capture, it is above all five interpolators on average, from $24.10$\dB for FILM to $24.63$\dB for EMA-VFI, and on nine of the ten clips.
Its SSIM is higher than theirs on nine clips, and in LPIPS, FILM and BiM-VFI are ahead of it on eight clips, EMA-VFI on seven, and SGM-VFI and VFIMamba on five.
Without motion correction (MC~\xmark), \method has $24.52$\dB and is less accurate on every clip in all three measures.
The models of \method and \rtdag hold $2.0$ million Gaussians on these clips, against $1.2$ million on Stage-Capture, and both take longer per clip, $101.0$ and $71.8$ minutes end to end.
No run reads the remaining $16$ cameras, so they are held out as in \cref{tab::hc}.
For clip 0008\_01, the only one whose raw data we kept, we prepare them in the same way.
At these cameras, \method has $17.17$ against $12.44$\dB for \rtdag at the interval midpoints and $17.89$ against $12.74$\dB at the captured timestamps, and it is higher on $13$ of the $16$ cameras.
Both methods fall below $10$\dB at $2$ of them, where Gaussians of the background float in front of the camera and cover the performer.

\begin{table}[!tb]\centering\footnotesize
\setlength{\tabcolsep}{2.0pt}
\caption{\textbf{Reported means and means after retraining.} Means over the nine Stage-Capture scenes reported in~\cite{retimegs} (R) and of the methods trained in our setting (T), with their LPIPS on VGG (V) and AlexNet (A). For 4DGaussians, R is the row that~\cite{retimegs} names Deform-GS, and the retrained RetimeGS is \rtdag.}
\label{tab::calib}
\begin{tabular}{lccccccc}
\toprule
 & \multicolumn{2}{c}{PSNR$\uparrow$} & \multicolumn{2}{c}{SSIM$\uparrow$} & \multicolumn{3}{c}{LPIPS$\downarrow$}\\
\cmidrule(lr){2-3}\cmidrule(lr){4-5}\cmidrule(lr){6-8}
Method & R & T & R & T & R & V & A\\
\midrule
4DGaussians~\cite{wu20244d} & 28.45 & 27.08 & 0.867 & 0.827 & 0.0272 & 0.0665 & 0.0456\\
STGS~\cite{li2024spacetime} & 25.34 & 23.10 & 0.825 & 0.782 & 0.0357 & 0.0796 & 0.0597\\
RetimeGS~\cite{retimegs} & 30.08 & 28.16 & 0.904 & 0.851 & 0.0225 & 0.0570 & 0.0365\\
2D Lifting & 28.79 & 26.01 & 0.886 & 0.811 & 0.0267 & 0.0745 & 0.0540\\
\midrule
\textbf{\method} & -- & 30.89 & -- & 0.902 & -- & 0.0417 & 0.0233\\
\bottomrule
\end{tabular}
\end{table}

\paragraph{Reported means and means after retraining.}
\Cref{tab::calib} puts the reported means next to the means after retraining for the methods that appear in both.
Our scene names follow the dataset release, in which the Undress and Pack Computer of RetimeGS are NewUndress and PutComputer.
RetimeGS cites 4DGaussians~\cite{wu20244d} for the baseline it names Deform-GS, so this baseline is paired with the retrained 4DGaussians.
The retrained 2D Lifting is STGS trained with the uncorrected intermediate frames of \method (\cref{tab::if}), which come from EMA-VFI in place of FILM.
All four retrained methods are below their reported PSNR and SSIM and above their reported LPIPS.
RetimeGS trains its Deform-GS and STGS inside its own framework with the MCMC strategy~\cite{mcmc3dgs}, and we run the released code of both, so \cref{tab::main} keeps the reported numbers in their own block and does not rank them with the retrained methods.
RetimeGS does not name the network of its LPIPS, and \cref{tab::main} uses AlexNet, the default of the LPIPS code.
On AlexNet, the gap of each method to its reported LPIPS shrinks to $41$--$57\%$ of the gap on VGG, and \method has $0.0233$ against the reported $0.0225$ of RetimeGS.
The network thus explains part of the LPIPS gap, and we cannot attribute the rest without the renderings of~\cite{retimegs}.
On AlexNet as on VGG, \method has the lowest LPIPS of the 4D methods of \cref{tab::scenes} on every scene.

\begin{table*}[!tb]\centering\footnotesize
\setlength{\tabcolsep}{3.2pt}
\caption{\textbf{Intermediate frames for other methods.} Foreground PSNR$\uparrow$ (dB) per scene and means of PSNR, SSIM$\uparrow$ and LPIPS$\downarrow$ (VGG), without and with the intermediate frames of \method before its motion correction.}
\label{tab::if}
\begin{tabular}{lcccccccccccc}
\toprule
Method & Walk & Bear & PickD. & Doll & NewUn. & OpenC. & PassD. & PutC. & Stretch & All & SSIM & LPIPS\\
\midrule
Deform-GS~\cite{yang2024deformable} & 21.12 & 22.86 & 22.14 & 20.98 & 25.47 & 26.57 & 21.70 & 25.45 & 19.67 & 22.88 & 0.780 & 0.0689\\
\quad + intermediate frames & 26.30 & 28.97 & 27.34 & 26.06 & 29.35 & 30.13 & 25.50 & 29.18 & 24.91 & 27.52 & 0.851 & 0.0607\\
STGS~\cite{li2024spacetime} & 20.18 & 21.57 & 21.51 & 21.74 & 26.81 & 26.68 & 22.20 & 26.34 & 20.82 & 23.10 & 0.782 & 0.0796\\
\quad + intermediate frames & 25.52 & 25.55 & 25.14 & 25.22 & 28.23 & 27.43 & 25.70 & 26.76 & 24.55 & 26.01 & 0.811 & 0.0745\\
4DGaussians~\cite{wu20244d} & 25.79 & 27.75 & 26.29 & 25.87 & 28.59 & 28.98 & 26.67 & 28.53 & 25.23 & 27.08 & 0.827 & 0.0665\\
\quad + intermediate frames & 26.35 & 27.92 & 26.35 & 25.93 & 28.72 & 29.03 & 26.30 & 28.37 & 25.48 & 27.16 & 0.829 & 0.0666\\
\midrule
\textbf{\method} & 31.14 & 31.58 & 30.80 & 29.08 & 31.32 & 32.02 & 30.21 & 31.35 & 30.52 & 30.89 & 0.902 & 0.0417\\
\bottomrule
\end{tabular}
\end{table*}

\paragraph{Intermediate frames for other methods.}
To test whether intermediate frames help other 4D methods, we train Deform-GS, STGS and 4DGaussians, each in its configuration of \cref{tab::main}, on the captured frames and, as in prior work, on the uncorrected intermediate frames of \method (\cref{tab::if}).
Deform-GS and STGS become more accurate on every scene in all three measures, and 4DGaussians changes by $+0.08$\dB, higher on seven scenes.
STGS gains $2.91$\dB, against the $3.45$\dB between the means that RetimeGS reports for STGS and for its 2D Lifting with FILM frames~\cite{retimegs}.
With these frames, each of the three stays below \method on every scene.

\begin{figure}[t]
\centering
\includegraphics[width=\columnwidth]{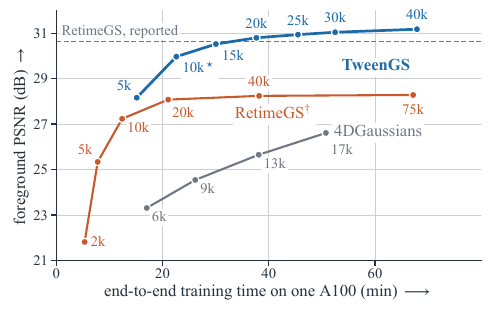}
\caption{\textbf{Accuracy and training time.} Foreground PSNR against the end-to-end training time defined in
\cref{tab::timequality}, both means over the validation scenes, each point labeled with its iteration count and $^\star$ marking the fast setting. The dashed line is the mean of the per-scene values that
RetimeGS reports for these scenes, whose training time it does not state.}
\label{fig::time}
\end{figure}
\begin{figure}[t]
\centering
\includegraphics[width=\columnwidth]{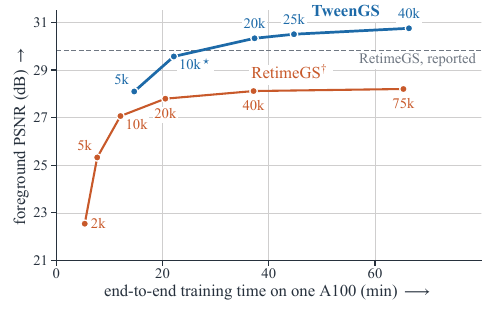}
\caption{\textbf{Accuracy and training time on the test scenes.} As in \cref{fig::time}, for the six test scenes, with runs at the
iteration counts of \cref{tab::timequality} plus $2$k for \rtdag; 4DGaussians was swept on the validation scenes only.}
\label{fig::time_test}
\end{figure}

\paragraph{Equal training time.}
An iteration of \method takes $91$ against $52$\,ms for \rtdag, since it renders two intermediate frames besides the captured one. The interpolator and the motion correction add $52$ and $162$\,s per scene to the $147$\,s of \vggto~\cite{vggt,vggtomega} and the $62$\,s of optical flow.
To compare the methods at equal training time, \cref{fig::time} plots the validation-scene means of the runs of \cref{tab::timequality}, of \method at $15$k and $30$k, of \rtdag at $2$k and of 4DGaussians at $6$k to $17$k iterations against the end-to-end time, and we interpolate them linearly in time.
On the validation scenes, \method is more accurate than \rtdag at every time from the $15.1$ minutes of \method at $5$k iterations to the $67.2$ minutes of \rtdag at $75$k iterations, by $0.66$ to $2.89$\dB.
On the six test scenes, with one run of each method at each iteration count (\cref{fig::time_test}), \method is more accurate than \rtdag at every time from the $14.7$ minutes of \method at $5$k iterations to the $65.4$ minutes of \rtdag at $75$k iterations, by $0.81$ to $2.54$\dB.
On these scenes, the fast setting takes $22.1$ minutes, against $20.5$ for \rtdag at $20$k iterations, and is more accurate on each of the six, $29.57$ against $27.79$\dB on average.
On both sets, only \rtdag has runs that take less time than the $5$k iterations of \method, so the comparison starts at that time.

\begin{table*}[!tb]\centering\footnotesize
\setlength{\tabcolsep}{3.4pt}
\caption{\textbf{Held-out cameras, per scene.} Foreground PSNR$\uparrow$ (dB) at the interval midpoints of the four held-out cameras, and means over the nine scenes at these cameras (midpoints and captured timestamps) and at the training cameras (midpoints). Iteration counts as in \cref{tab::hc}.}
\label{tab::hc_scenes}
\begin{tabular}{lcccccccccccc}
\toprule
& \multicolumn{10}{c}{Held-out cameras, interval midpoints} & Held-out & Training\\
\cmidrule(lr){2-11}
Method & Walk & Bear & PickD. & Doll & NewUn. & OpenC. & PassD. & PutC. & Stretch & All & captured & midpoints\\
\midrule
Deform-GS~\cite{yang2024deformable} & 20.98 & 21.45 & 19.86 & 19.07 & 24.91 & 22.11 & 19.88 & 23.55 & 18.60 & 21.16 & 22.94 & 22.92\\
STGS~\cite{li2024spacetime} & 19.16 & 18.93 & 18.04 & 18.10 & 24.43 & 21.75 & 21.12 & 22.90 & 18.40 & 20.32 & 22.10 & 23.03\\
4DGaussians~\cite{wu20244d} & 16.89 & 18.09 & 19.68 & 23.39 & 25.83 & 23.94 & 23.42 & 20.86 & 19.10 & 21.25 & 21.45 & 25.64\\
\rtdag, $40$k iterations as in \cref{tab::main} & 22.47 & 17.95 & 20.94 & 14.63 & 22.52 & 19.09 & 19.26 & 22.70 & 15.34 & 19.43 & 19.83 & 28.33\\
\rtdag & 23.87 & 22.90 & 22.55 & 18.83 & 23.07 & 20.09 & 21.11 & 22.36 & 15.37 & 21.13 & 21.82 & 25.52\\
\midrule
\method, fast setting & 25.30 & 26.21 & 25.29 & 24.57 & 27.00 & 22.04 & 21.06 & 22.86 & 24.74 & 24.34 & 24.72 & 29.92\\
\textbf{\method} & 25.61 & 25.86 & 24.29 & 24.84 & 27.83 & 20.53 & 21.96 & 23.31 & 21.77 & 24.00 & 24.46 & 31.14\\
\bottomrule
\end{tabular}
\end{table*}
\paragraph{Held-out cameras.}
\Cref{tab::hc_scenes} gives the midpoint scores of \cref{tab::hc} per scene.
No image, mask, optical flow, \vggto view or intermediate frame of cameras 3, 11, 19 and 27 is read, and each method is trained on the even frames of the other $28$ cameras, with the \vggto views of cameras 0, 2, 5, 7, 9, 12, 14, 16, 18 and 21.
\method runs its two settings of \cref{tab::main}. Every other method runs whichever of four iteration counts (five for \rtdag) gives the best mean at the held-out cameras on the validation scenes: $20$k for Deform-GS, $5$k for \rtdag, and the default counts, $17$k for 4DGaussians and $25$k for STGS. \Cref{tab::hc_scenes} adds \rtdag at the $40$k iterations of \cref{tab::main}.
The $40$k setting of \method is above \rtdag at both of its iteration counts on all nine scenes, above STGS on eight and above Deform-GS and 4DGaussians on seven.
The fast setting is more accurate than the $40$k setting at the held-out cameras on four scenes and on average, whereas on the training images, the captured frames of the training cameras, the $40$k setting reaches $33.77$ against $31.37$\dB.

\section{Analyses of \method}
\label{sec::supp_analysis}

\begin{table*}[!tb]\centering\footnotesize
\setlength{\tabcolsep}{3.2pt}
\caption{\textbf{Per-scene ablation.} Foreground PSNR$\uparrow$ (dB) and SSIM$\uparrow$ of the rows of \cref{tab::ablation} on each scene, with its settings and abbreviations; the last row of each block is \method.}
\label{tab::abl_scenes}
\begin{tabular}{cccccc@{\hspace{6pt}}cccccccccc}
\toprule
IF & MC & Interp. & Per iter. & Alloc. & Win. & Walk & Bear & PickD. & Doll & NewUn. & OpenC. & PassD. & PutC. & Stretch & All\\
\midrule
\multicolumn{16}{l}{\textit{PSNR$\uparrow$}}\\
\xmark & -- & -- & 1+0 & \cmark & \cmark & 29.95 & 31.04 & 29.22 & 28.75 & 30.21 & 29.97 & 29.18 & 29.87 & 29.55 & 29.75\\
\xmark & -- & -- & 3+0 & \cmark & \cmark & 30.50 & 31.83 & 30.39 & 29.27 & 30.98 & 31.36 & 30.13 & 30.82 & 30.55 & 30.65\\
\cmark & \xmark & EMA & 1+2 & \cmark & \cmark & 30.84 & 31.02 & 30.34 & 28.47 & 31.10 & 31.80 & 29.88 & 31.07 & 30.34 & 30.54\\
\cmark & \xmark & Avg. & 1+2 & \cmark & \cmark & 23.62 & 23.70 & 24.04 & -- & -- & -- & -- & -- & -- & --\\
\cmark & \xmark & FILM & 1+2 & \cmark & \cmark & 30.43 & 29.85 & 29.52 & 27.90 & 30.91 & 31.74 & 29.44 & 31.02 & 29.53 & 30.04\\
\cmark & \cmark & EMA & 1+1 & \cmark & \cmark & 30.98 & 31.56 & 30.48 & 29.01 & 31.05 & 31.56 & 29.98 & 31.13 & 30.44 & 30.69\\
\cmark & \cmark & FILM & 1+2 & \cmark & \cmark & 30.83 & 30.88 & 30.32 & 28.54 & 31.12 & 31.89 & 29.83 & 31.49 & 29.94 & 30.54\\
\cmark & \cmark & EMA & 1+2 & \cmark & \xmark & 30.72 & 31.17 & 30.43 & 28.95 & 31.18 & 31.81 & 29.98 & 31.19 & 30.11 & 30.62\\
\cmark & \cmark & EMA & 1+2 & \xmark & \cmark & 30.91 & 31.40 & 30.59 & 28.80 & 30.96 & 31.51 & 30.04 & 30.94 & 30.23 & 30.60\\
\midrule
\cmark & \cmark & EMA & 1+2 & \cmark & \cmark & 31.14 & 31.58 & 30.80 & 29.08 & 31.32 & 32.02 & 30.21 & 31.35 & 30.52 & 30.89\\
\midrule
\multicolumn{16}{l}{\textit{SSIM$\uparrow$}}\\
\xmark & -- & -- & 1+0 & \cmark & \cmark & 0.886 & 0.873 & 0.857 & 0.879 & 0.845 & 0.871 & 0.836 & 0.881 & 0.891 & 0.869\\
\xmark & -- & -- & 3+0 & \cmark & \cmark & 0.898 & 0.886 & 0.886 & 0.894 & 0.863 & 0.895 & 0.861 & 0.901 & 0.912 & 0.888\\
\cmark & \xmark & EMA & 1+2 & \cmark & \cmark & 0.911 & 0.891 & 0.899 & 0.895 & 0.876 & 0.908 & 0.873 & 0.910 & 0.919 & 0.898\\
\cmark & \xmark & Avg. & 1+2 & \cmark & \cmark & 0.749 & 0.798 & 0.798 & -- & -- & -- & -- & -- & -- & --\\
\cmark & \xmark & FILM & 1+2 & \cmark & \cmark & 0.906 & 0.882 & 0.892 & 0.889 & 0.874 & 0.907 & 0.870 & 0.911 & 0.913 & 0.894\\
\cmark & \cmark & EMA & 1+1 & \cmark & \cmark & 0.911 & 0.892 & 0.894 & 0.899 & 0.872 & 0.903 & 0.869 & 0.909 & 0.917 & 0.896\\
\cmark & \cmark & FILM & 1+2 & \cmark & \cmark & 0.911 & 0.892 & 0.901 & 0.899 & 0.876 & 0.909 & 0.875 & 0.915 & 0.918 & 0.899\\
\cmark & \cmark & EMA & 1+2 & \cmark & \xmark & 0.908 & 0.891 & 0.897 & 0.899 & 0.875 & 0.907 & 0.872 & 0.911 & 0.917 & 0.897\\
\cmark & \cmark & EMA & 1+2 & \xmark & \cmark & 0.912 & 0.894 & 0.900 & 0.900 & 0.875 & 0.906 & 0.874 & 0.910 & 0.920 & 0.899\\
\midrule
\cmark & \cmark & EMA & 1+2 & \cmark & \cmark & 0.914 & 0.896 & 0.903 & 0.902 & 0.878 & 0.910 & 0.877 & 0.914 & 0.921 & 0.902\\
\bottomrule
\end{tabular}
\end{table*}

\paragraph{Ablation per scene.}
\Cref{tab::abl_scenes} shows whether \method outperforms each of the other rows of \cref{tab::ablation} on every scene.
\method does so in PSNR and SSIM, with two exceptions: the model trained on three captured frames per iteration (3+0) has a higher PSNR on Bear, Doll and Stretch, and \method with FILM in place of EMA-VFI has a higher PSNR and SSIM on PutComputer.

\paragraph{Accuracy by motion.}
For \cref{tab::motion}, we bin the performer pixels of every fourth camera by the larger magnitude of the RAFT flows from the ground truth to its two neighboring frames of the $22$\,fps video, computed at $512{\times}384$ with $12$ updates and scaled to pixels at $1024{\times}750$, pool the squared error of each bin per scene, and average the PSNR over the nine scenes.
Here and in \cref{sec::sota,sec::ablation}, the fastest pixels move by $20$ pixels or more.
On average, from the captured timestamps to the midpoints, \rtdag loses more accuracy on faster pixels: its PSNR at the midpoints falls from the slowest to the fastest bin, whereas at the captured timestamps it rises.
In every scene, this loss is larger for the fastest than for the slowest pixels, though it does not grow from each bin to the next on Walk, Bear, OpenCase, PutComputer and Stretch.
In every scene and for both \rtdag and \method, rendering only $\mathcal{G}_k$ and the static Gaussians at the midpoints is nearly as accurate as rendering all Gaussians, whereas at a captured timestamp, rendering each of the two groups that meet there with the static Gaussians and the temporal opacity of \cref{eq::topac} is far less accurate.
A group thus forms almost the whole performer at its midpoint but not at a captured timestamp.
The corrected frames that \method fits at the midpoints have on average a higher PSNR than the 1+0 model in each bin below $20$ pixels and a lower one in the fastest (\cref{sec::ablation}).
In PSNR, \method itself leads the one-pass frames it corrects from $2$ pixels of motion on and over the whole mask, but the corrected frames only from $10$ pixels on.

\begin{table}[!tb]\centering\footnotesize
\setlength{\tabcolsep}{3.0pt}
\caption{\textbf{Errors of the interpolated frames.} Change of the foreground PSNR (dB) by the oracle warp onto the ground truth and by the motion correction of \method on the pixels whose path bends ($b{\geq}1$), the others and the whole mask, pooled over every fourth camera of the nine scenes. The EMA-VFI frames are the one-pass frames that \method corrects, the earlier model is a version of \method trained on them without the correction, and the ground truth is blurred by a Gaussian of $1.5$ pixels.}
\label{tab::err}
\begin{tabular}{lccc}
\toprule
Images & $b{\geq}1$ & $b{<}1$ & All\\
\midrule
\multicolumn{4}{l}{\textit{Oracle warp onto the ground truth}}\\
EMA-VFI frames, midpoints & +2.53 & +1.33 & +2.05\\
Earlier model, midpoints & +1.79 & +0.35 & +1.04\\
Earlier model, captured frames & +0.02 & +0.02 & +0.02\\
Blurred ground truth, midpoints & $-$0.02 & $-$0.02 & $-$0.02\\
\midrule
\multicolumn{4}{l}{\textit{Motion correction}}\\
EMA-VFI frames, midpoints & +0.99 & +0.84 & +0.94\\
\bottomrule
\end{tabular}
\end{table}

\paragraph{Errors of the interpolated frames.}
To measure misplacement, we warp each image of \cref{tab::err} onto its ground truth with the full-resolution RAFT flow from the ground truth to the image, an oracle used only for this analysis, and score it before and after on every fourth camera of the nine scenes, with their pixels pooled.
The path of a performer pixel bends if $b=\tfrac{1}{2}|\bm{f}_{-}+\bm{f}_{+}|\geq1$ pixel, with $\bm{f}_{-}$ and $\bm{f}_{+}$ the RAFT flows of \cref{tab::motion} from the ground truth to the previous and the next frame.
On these pixels, the warp raises the EMA-VFI frames by $2.53$\dB, on every scene, and the renderings of an earlier version of \method, trained on the uncorrected frames, by $1.79$\dB at the interval midpoints.
The same warp changes the renderings at the captured frames, where nothing is misplaced, by $0.02$\dB and the blurred ground truth by $-0.02$\dB, so it corrects position and not appearance.
On these pixels, much of the error of the interpolated frames therefore lies in the position of the moving content, and a model trained on them inherits it.

\begin{table}[!tb]\centering\footnotesize
\setlength{\tabcolsep}{3.0pt}
\caption{\textbf{Motion-correction variants.} Change of the foreground PSNR (dB) of the interpolated frames by each variant on every fourth camera of the validation scenes, on the pixels whose path bends ($b{\geq}1$), the others and the whole mask, and its time for eight cameras of a scene on one A100 (s).}
\label{tab::mcvar}
\begin{tabular}{lcccc}
\toprule
Variant & $b{\geq}1$ & $b{<}1$ & All & s\\
\midrule
Midpoint term only & $-$1.86 & $-$0.59 & $-$1.52 & 66\\
Curvature term only & +0.51 & +0.26 & +0.44 & 81\\
Both terms & +0.65 & +0.30 & +0.54 & 81\\
\quad + forward-backward check & +1.13 & +0.65 & +0.98 & 100\\
\quad + smoothing, 3 px & +1.29 & +0.79 & +1.13 & 100\\
\quad + smoothing, 5 px & +1.40 & +0.86 & +1.23 & 100\\
\quad + smoothing, 8 px & +1.48 & +0.90 & +1.30 & 100\\
\quad + smoothing, 12 px & +1.50 & +0.90 & +1.31 & 99\\
\midrule
CoTracker3 accelerations, 3 px & +0.94 & +0.53 & +0.81 & 938\\
\midrule
12 px, batched flows & +1.50 & +0.90 & +1.31 & 50\\
\quad flows at half resolution & +1.21 & +0.67 & +1.04 & 17\\
\quad flows at 0.75 resolution & +1.31 & +0.81 & +1.15 & 30\\
\quad 12 RAFT updates & +1.51 & +0.91 & +1.32 & 37\\
\bottomrule
\end{tabular}
\end{table}

\paragraph{Motion-correction variants.}
\Cref{tab::mcvar} scores the variants of the correction against the ground truth on the validation scenes, on which its design was chosen in the order of the rows.
The midpoint term, the first of \cref{eq::mc}, alone lowers the frames, and the curvature term, the second, alone raises them.
Both terms with the forward-backward check and the smoothing of $\bm{\delta}$ raise them by more than a decibel where paths bend, and most with the $12$-pixel smoothing of \method.
Accelerations from CoTracker3~\cite{cotracker3} point tracks raise them less and take about nine times as long.
Batched flows with $12$ instead of $20$ RAFT updates keep the gain at less than half the time, whereas flows at a reduced resolution lose part of it.
To save memory, \method runs the last variant with two frame pairs per batch instead of sixteen, with the same gains and $12\%$ more time.
The correction of \method raises the interpolated frames where paths bend on each of the nine scenes, by $0.99$\dB with their pixels pooled, and by $0.94$\dB over the whole mask (\cref{tab::err}).

\begin{table}[!tb]\centering\footnotesize
\setlength{\tabcolsep}{4pt}
\caption{\textbf{Interpolator settings.} Foreground PSNR$\uparrow$ (dB) of the EMA-VFI interpolated frames of the validation scenes against the held-out frames, time to write the $512$ frames of a scene on one A100 (s) and peak GPU memory (GB).}
\label{tab::interp}
\begin{tabular}{lccc}
\toprule
Setting & PSNR$\uparrow$ & Time$\downarrow$ & Mem.$\downarrow$\\
\midrule
Official, with flip & 30.91 & 129.7 & 3.91\\
One pass, FP32, batch 1 & 30.66 & 79.5 & 2.09\\
One pass, TF32, batch 4 (\method) & 30.66 & 52.5 & 8.34\\
One pass, bf16, batch 4 & 30.64 & 58.5 & 5.70\\
\bottomrule
\end{tabular}
\end{table}

\paragraph{Interpolator settings.}
To save time, \method runs EMA-VFI with four frame pairs per batch and TF32 arithmetic, and without the test-time augmentation of its official setting, which averages each prediction with that of the flipped input.
The official setting gives the EMA-VFI rows of the tables that are not marked one pass.
The setting of \method was chosen, by a rule fixed before any training run used it, as the fastest in \cref{tab::interp} whose frames are within $0.3$\dB of the official ones on the validation scenes.
In runs of $20$k iterations on these scenes, training on its frames instead of the official ones lowered the PSNR of the model by $0.04$\dB and shortened training.

\begin{table}[!tb]\centering\footnotesize
\setlength{\tabcolsep}{4pt}
\caption{\textbf{Interpolators.} As in \cref{tab::interp}, for each interpolator on all nine scenes.}
\label{tab::vfi}
\begin{tabular}{lccc}
\toprule
Interpolator & PSNR$\uparrow$ & Time$\downarrow$ & Mem.$\downarrow$\\
\midrule
EMA-VFI~\cite{emavfi}, official setting & 30.99 & 134.1 & 3.91\\
EMA-VFI, one pass (\method) & 30.77 & 51.7 & 8.34\\
SGM-VFI~\cite{sgmvfi} & 30.13 & 136.8 & 2.90\\
VFIMamba~\cite{vfimamba} & 31.24 & 153.4 & 3.97\\
BiM-VFI~\cite{bimvfi} & 29.66 & 88.5 & 2.03\\
\bottomrule
\end{tabular}
\end{table}

\paragraph{Other interpolators.}
\Cref{tab::vfi} adds three recent interpolators that could replace EMA-VFI, each with its released weights and the inference settings of its official code, in full precision and one frame pair at a time.
Under a rule fixed before any of their frames was scored, \method is trained on the frames of an interpolator only if they are on average at least as accurate as the one-pass EMA-VFI frames, and the interpolator is adopted only if the model gains at least $0.15$\dB and is more accurate on at least seven of the nine scenes.
Only VFIMamba qualifies.
Its frames are $0.47$\dB more accurate, but the model trained on them is $0.14$\dB less accurate on average and on five of the nine scenes, so \method keeps EMA-VFI; this test predates motion correction and compares uncorrected frames.

\section{Compressed Models on a Headset}
\label{sec::supp_deploy}

\begin{figure}[t]
\centering
\includegraphics[width=\columnwidth]{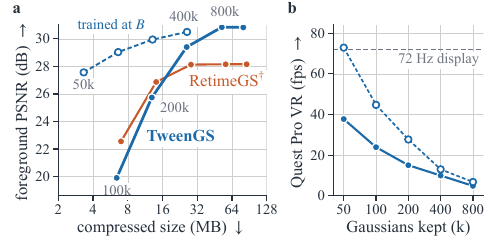}
\caption{\textbf{Compressed size and headset frame rate.} \textbf{Panel a:} foreground PSNR against the size of the compressed models of
\method (blue) and \rtdag (orange) in \cref{tab::deploy,tab::pb}, means over the nine scenes, labeled with the Gaussians kept
(rightmost: all); hollow, dashed: models trained at budgets of $50$k to $400$k. The uncompressed models of about $346$\,MB are within $0.07$\,dB of the compressed ones with all Gaussians and
are not drawn. \textbf{Panel b:} frame rate of the web viewer in VR on a Quest Pro for the compressed models of \method ranked from the full models on Walk,
at full (filled, solid) and $0.7$ (hollow, dashed) resolution, with the $72$\,Hz refresh rate of its display.}
\label{fig::deploy}
\end{figure}
\begin{table}[!tb]\centering\footnotesize
\setlength{\tabcolsep}{5pt}
\caption{\textbf{Compressed models on the headset.} Frame rate (fps$\uparrow$) of the web viewer in VR on a Quest Pro for Walk, at full and $0.7$ resolution, of the compressed models of \method ranked from the full models (\cref{tab::deploy}) and trained at the budget (\cref{tab::pb}).}
\label{tab::quest}
\begin{tabular}{ccccc}
\toprule
 & \multicolumn{2}{c}{Ranked} & \multicolumn{2}{c}{Trained at $B$}\\
\cmidrule(lr){2-3}\cmidrule(lr){4-5}
$B$ & Full & $0.7$ & Full & $0.7$\\
\midrule
all & 4.4 & 6.2 & -- & --\\
800k & 4.9 & 6.8 & 5.9 & 10.0\\
400k & 10.0 & 13.0 & 10.0 & 14.6\\
200k & 15.1 & 27.7 & 13.1 & 24.7\\
100k & 23.9 & 44.7 & 18.9 & 36.9\\
50k & 37.8 & 72.9 & 24.6 & 46.3\\
\bottomrule
\end{tabular}
\end{table}

\paragraph{Trade-off on the headset.}
\Cref{fig::deploy} and \cref{tab::quest} show how the budget $B$ affects the accuracy of the ranked models of both methods and, for \method, the frame rate of the web viewer in VR on a Quest Pro.
The accuracy of the full model holds down to $800$k Gaussians for \method and $400$k for \rtdag, and falls below these budgets, faster for \method, while the frame rate rises as the budget falls.
On this headset the budget therefore trades accuracy for frame rate.
The ranked $800$k model of \method, the smallest that keeps this accuracy, renders at $4.9$ frames per second, or $6.8$ at $0.7$ of the resolution.
On the desktop, the web viewer renders it at $310$ frames per second for Walk and matches the training renderer at a PSNR of $58.7$\dB.

\begin{table}[!tb]\centering\footnotesize
\setlength{\tabcolsep}{2.3pt}
\caption{\textbf{Compressed models trained at the budget.} Models of \method trained at a budget of $B$ Gaussians and compressed as in \cref{tab::deploy}, with the SSIM$\uparrow$ of the compressed model and the end-to-end training time on one A100 (min), both means over the nine scenes, and the wall-clock frame rate of the slowest scene on the Quadro RTX 6000 (fps); the other columns are those of \cref{tab::deploy}.}
\label{tab::pb}
\begin{tabular}{cccccccc}
\toprule
$B$ & MB$\downarrow$ & PSNR$\uparrow$ & SSIM$\uparrow$ & min$\downarrow$ & ms$\downarrow$ & fps$\uparrow$ & Desk.$\uparrow$\\
\midrule
800k & 52.3 & 30.83 & 0.898 & 64.4 & 3.24 & 282 & 349\\
400k & 26.1 & 30.50 & 0.892 & 60.2 & 1.87 & 432 & 416\\
200k & 13.1 & 29.94 & 0.879 & 58.0 & 1.05 & 545 & 565\\
100k & 6.6 & 29.03 & 0.856 & 56.4 & 0.64 & 620 & 711\\
50k & 3.3 & 27.56 & 0.820 & 55.6 & 0.44 & 656 & 854\\
\bottomrule
\end{tabular}
\end{table}
\paragraph{Compressed models trained at the budget.}
\Cref{tab::pb} evaluates the compressed models of \method trained at each budget (\cref{sec::package}).
Each holds all the Gaussians of its model, so quantization is its only loss against that model, and below $800$k Gaussians these compressed models lose far less accuracy than those ranked from the full models.
At $200$k Gaussians and below, they render more slowly on the headset than the ranked models with as many Gaussians, $18.9$ against $23.9$ frames per second at $100$k.

\section{Implementation Details}
\label{sec::supp_impl}

\paragraph{Pseudocode.}
\Cref{alg::mc,alg::train} summarize motion correction and the training of \method; the paragraphs below give the details.

\begin{algorithm}[t]
\caption{\textbf{Motion correction of camera $c$.} The flows come from RAFT, the forward-backward check is that of the motion-correction paragraph below, and $G_{12}$ is a Gaussian of standard deviation $12$ pixels.}
\label{alg::mc}
\footnotesize
\begin{algorithmic}[1]
\Require captured frames $\bm{I}_{c,0},\dots,\bm{I}_{c,K}$; interpolated frames $\tilde{\bm{I}}_{c,k}=\Phi(\bm{I}_{c,k},\bm{I}_{c,k+1})$, $k=0,\dots,K-1$
\For{$j\in J=\{1,\dots,K-1\}$}
  \State $\bm{a}_j\gets\bm{f}_{j\to j+1}+\bm{f}_{j\to j-1}$
\EndFor
\For{$k=0,\dots,K-1$}
  \For{$j\in\{k,k+1\}$}
    \State $\bm{f}_{\tilde{I}\to j},\bm{f}_{j\to\tilde{I}}\gets$ flows between $\tilde{\bm{I}}_{c,k}$ and $\bm{I}_{c,j}$
    \State $V_j\gets$ pixels where $\bm{f}_{\tilde{I}\to j}$ passes the forward-backward check
  \EndFor
  \State $\bar{\bm{a}}(\bm{y})\gets$ mean of $\bm{a}_j\bigl(\bm{y}+\bm{f}_{\tilde{I}\to j}(\bm{y})\bigr)$ over $j\in\{k,k+1\}\cap J$
  \State $\bm{\delta}\gets\tfrac{1}{2}\bigl(\bm{f}_{\tilde{I}\to k}+\bm{f}_{\tilde{I}\to k+1}\bigr)-\tfrac{1}{8}\bar{\bm{a}}$ \Comment{\cref{eq::mc}}
  \State $\bm{\delta}(\bm{y})\gets\bm{0}$ for $\bm{y}\notin V_k\cap V_{k+1}$
  \State $\bm{\delta}\gets G_{12}*\bm{\delta}$
  \State $\bm{\delta}(\bm{y})\gets\bm{\delta}(\bm{y})\min\bigl(1,16/|\bm{\delta}(\bm{y})|\bigr)$
  \State $\tilde{\bm{I}}_{c,k}\gets\tilde{\bm{I}}_{c,k}$ resampled bicubically at $\bm{y}-\bm{\delta}(\bm{y})$
\EndFor
\end{algorithmic}
\end{algorithm}

\begin{algorithm}[t]
\caption{\textbf{Training of \method on one scene.} The loss is that of \cref{eq::obj}. Renderings have half resolution in the first half of the iterations, and $\mathcal{L}_{\mathrm{cap}}$ and its schedules follow the paragraphs below.}
\label{alg::train}
\footnotesize
\begin{algorithmic}[1]
\Require frames $\bm{I}_{c,k}$, masks $\bm{M}_{c,k}$, corrected intermediate frames $\tilde{\bm{I}}_{c,k}$ (\cref{alg::mc}); $S$ iterations; optional budget $B$
\State initialize from \vggto depth (\cref{sec::capacity}), with zero velocities:
\Cont background with $\tau_i=\tfrac{1}{2}$ and $\ell_i=r_i=1$,
\Cont performer of interval $k$ with $\tau_i=\tmid$ and $\ell_i=r_i=\halfdt$
\For{$s=1,\dots,S$}
  \State sample a captured frame $(c,k)$ and intermediate frames
  \Cont $(c_1,k_1)$ and $(c_2,k_2)$ with $k_1\neq k_2$
  \State $\mathcal{L}\gets\mathcal{L}_{\mathrm{cap}}+\frac{1}{2}\sum_{n=1}^{2}\mathcal{L}_{\mathrm{ph}}\bigl(\hat{\bm{I}}_{c_n}(\tmid[k_n]),\tilde{\bm{I}}_{c_n,k_n}\bigr)$
  \State Adam step on all attributes except $\tau_i$, $\ell_i$ and $r_i$ \Comment{fixed windows}
  \If{$s$ is a relocation step and $s\le0.8\,S$}
    \State MCMC moves the Gaussians with $\sigma(o_i)\le0.005$ to copies of
    \Cont Gaussians drawn with weight $\sigma(o_i)$,
    \Cont five times higher on the performer
  \EndIf
  \If{$s$ is a multiple of $500$}
    \State assign the Gaussians to the performer anew
  \EndIf
  \If{$B$ is given and $s=S/2$}
    \State keep the $B$ Gaussians with the highest $\sigma(o_i)$
  \EndIf
\EndFor
\State keep the $B$ Gaussians with the highest $\sigma(o_i)$ and store them
\Cont quantized (\cref{sec::package})
\end{algorithmic}
\end{algorithm}

\paragraph{Initial Gaussians.}
\vggto uses its released checkpoint of $1$B parameters at a width of $512$ pixels and runs on cameras $0, 3, \dots, 27$ of the $32$, ten views for each captured timestamp; the runs with held-out cameras use the ten views listed in \cref{sec::supp_comp}.
\vggto predicts depth up to scale, so each view takes the silhouette-consistent scale, at which its performer lands inside the masks of the other cameras.
This scale is searched over $48$ log-spaced values between $0.5$ and $20$ and then over $17$ values around the best one.
Small masks give noisy scales, so a view whose scale is more than a factor of $e^{0.2}$ from the median at its timestamp takes the median.
In the base initialization, every fifth pixel at the \vggto resolution becomes a Gaussian of the interval that starts at its timestamp, with a scale of $1.5$\,cm, an opacity of $0.1$, the identity rotation, the color of the pixel and zero velocities, which gives $1{,}219{,}520$ Gaussians per Stage-Capture scene.

\paragraph{Our implementation of RetimeGS.}
\Cref{sec::supp_retime} describes our implementation of RetimeGS, which \rtdag and \method share.
\method adds to it the components of \cref{sec::ics,sec::capacity,sec::package}, including the fixed windows, whose half-widths are not optimized; the training paragraph below gives its other differences.
Both methods assign a Gaussian to the performer if its center at $\tau_i$ projects inside the masks at the captured timestamp $t_k$ with $t_k\le\tau_i<t_{k+1}$ in at least half of the cameras whose image contains its projection.
Both clamp the half-widths of the performer Gaussians at $\kappa=1.5$ half intervals and stretch only Gaussians off the performer (\cref{tab::retime_spec}); in \method, the clamp shortens only the background and stretched Gaussians that the periodic assignment moves to the performer.

\paragraph{Training.}
Each iteration samples the captured frame and the two intermediate frames of \cref{eq::obj} uniformly.
During the first half of the iterations of \method, every rendering of an iteration, for the images, the flow and the triple rendering, has $512{\times}375$ pixels and the intrinsics halved, against targets and masks averaged over $2{\times}2$ pixels and optical flow averaged and halved.
The second half of its iterations, every iteration of \rtdag and every evaluation use $1024{\times}750$.
In an earlier implementation without the savings below and without LPIPS on the intermediate frames, the half-resolution first half made the $40$k schedule $25\%$ shorter than at full resolution throughout, at $30.56$ against $30.60$\dB on the validation scenes.
\Cref{eq::topac} uses $\gamma=0.005$, as in RetimeGS, and rendering clamps scales at $0.1$\,m.
\Cref{eq::ph} uses $\lambda=0.2$ and $\lambda_{\mathrm{p}}=0.1$ on the captured and the intermediate frames, SSIM with an $11{\times}11$ box window and zero padding, and LPIPS on the VGG network in bfloat16 at half the resolution of the rendering.
In an earlier version of \method with uncorrected intermediate frames and optimized half-widths, removing LPIPS from these frames shortened training by $10\%$ but raised the mean LPIPS on VGG of the nine scenes from $0.0430$ to $0.0465$, higher on every scene.
In \cref{eq::cap,eq::obj}, $\lambda_{\mathrm{f}}=20$ until half of the iterations and then decays linearly to zero at $60\%$ of them, $\lambda_{\mathrm{tr}}=0.3$, each of the two intermediate frames of an iteration has the weight $0.5$, and $\mathcal{L}_{\mathrm{reg}}$ adds $0.01$ times the mean opacity, $0.1$ times the mean scale and the L1 penalty on outer velocities given below.
The flows of $\mathcal{L}_{\mathrm{flow}}$ come from RAFT-large with the default weights of torchvision and $12$ updates, on frames resized to a multiple of eight pixels, and are resized back to the frame.
At the temporal mean of a Gaussian, $u=\tfrac{1}{2}$, and \cref{eq::ctrl,eq::traj} give $\bm{x}_i(\tau_i)=\bm{\mu}_i+\tfrac{1}{16}d_i\bigl(\bm{v}^{-}_i-\bm{v}^{+}_i\bigr)$, so an intermediate frame acts on the pseudo-mean of a Gaussian and on the difference of its outer velocities, besides its shape, opacity and color.
Once the flow weight is zero, the outer velocities of the Gaussians whose half-widths stay within $\kappa$ half intervals are restored after every iteration, and an L1 penalty of weight $1$ holds the outer velocities of the other Gaussians at $\bm{v}_i$ throughout training, so that in this phase the intermediate frames move the pseudo-means and not the path curvature.
The MCMC strategy has a cap of one million Gaussians, which the initial Gaussians already exceed, so the Gaussian count stays fixed.
Until $80\%$ of the iterations, MCMC relocates Gaussians with an opacity of at most $0.005$ onto copies of others, and each copy takes all attributes of its source, including $\tau_i$, $\ell_i$, $r_i$ and the velocities.
Adam~\cite{kingma2015adam} uses learning rates of $1.6{\times}10^{-4}$ for pseudo-means, $5{\times}10^{-3}$ for scales, $10^{-3}$ for rotations and velocities, $5{\times}10^{-2}$ for opacities, $2.5{\times}10^{-3}$ and $1.25{\times}10^{-4}$ for the constant and higher-order SH coefficients and, in \rtdag, $10^{-2}$ for the half-widths, and all of them decay to $1\%$ over the last tenth of the iterations.
The start and period of relocation and the periods of stretching and performer assignment are set for $20$k iterations; \rtdag scales them with the number of iterations, and \method keeps them at every number of iterations.

\paragraph{Shared implementation.}
One training implementation, timed in \cref{tab::timequality}, serves \rtdag and \method.
A Gaussian whose opacity at a given time is below $1/255$, the threshold at which the rasterizer discards it, contributes no pixel and receives no gradient.
At each rendered timestamp, the implementation therefore passes to the rasterizer only the Gaussians whose temporal opacity can reach that threshold.
It evaluates the motion, opacity and color of each Gaussian once per rendered timestamp and iteration for all renderings of that iteration, gathers the parameters of the selected Gaussians once per iteration, updates them with a fused Adam step, and decodes the images on eight threads.
Over the first $120$ iterations of a run of each method, the loss differs from that of the straightforward implementation by no more than the difference between two runs of the latter, since only the order of floating-point sums changes.
The training time falls to about half for both methods.
After these savings, the largest share of the time of a full-resolution iteration goes to the convolution that evaluates the $11{\times}11$ box window of the SSIM loss, which runs in TF32 on the A100.
The implementation computes the same window as two one-dimensional box filters, which is faster and closer to the exact value, fuses the per-Gaussian evaluation of the trajectory, the temporal opacity and the covariance, and keeps the masks and the initialization data in host memory.
These changes shorten the runs of an earlier version of \method at $40$k iterations and of \rtdag at $20$k iterations by another $39\%$ and $33\%$, and their mean PSNR changes by at most $0.03$\dB.

\paragraph{Interpolator.}
For \method, EMA-VFI runs its released checkpoint in one pass per frame pair, four pairs per batch, with TF32 arithmetic and the high-resolution inference of its authors, which estimates the motion at half resolution; its official setting adds test-time augmentation and runs in full precision.
It writes $512$ interpolated frames per scene, one for each of the $16$ interval midpoints and $32$ cameras, in $0.9$ minutes on one A100 on average.
Its process intercepts every image read and aborts if it opens a held-out frame or any mask.

\paragraph{Motion correction.}
The correction runs RAFT-large with the default weights of torchvision at full resolution, padded to a multiple of eight, with $12$ updates and two frame pairs per batch.
Per camera it computes the flows from each interior captured frame to its two captured neighbors, which give $\bm{a}_j$, and between each interpolated frame and its two captured frames in both directions.
With $\bm{f}_{j\to\tilde{I}}$ the reverse flow, $\bm{f}_{\tilde{I}\to j}$ fails the forward-backward check at $\bm{y}$ where $|\bm{f}_{\tilde{I}\to j}(\bm{y})+\bm{f}_{j\to\tilde{I}}(\bm{y}+\bm{f}_{\tilde{I}\to j}(\bm{y}))|$ is at least one pixel plus $5\%$ of $|\bm{f}_{\tilde{I}\to j}(\bm{y})|$, and $\bm{\delta}$ is zeroed where either flow fails.
$\bar{\bm{a}}$ averages the accelerations that exist, so at the first and the last interval it takes the one inside the clip.
$\bm{\delta}$ is then smoothed by a separable Gaussian of standard deviation $12$ pixels and clamped in length at $16$ pixels, and the frame is resampled bicubically.
The correction reads only the captured frames of the camera and its interpolated frames and writes the $512$ corrected frames of a scene in $162$\,s on one A100 on average.

\paragraph{Performer-centered capacity.}
For the allocation, the background Gaussians come from the base grid of every fifth pixel outside the masks at the captured timestamps $t_0$, $t_5$, $t_{10}$ and $t_{15}$, with $\tau_i=\tfrac{1}{2}$, the middle of the clip, and half-widths of one.
The performer Gaussians come from the captured frames at the timestamp that starts each interval, as in the base initialization, on a grid of stride $5/\sqrt{\rho}$ pixels, where $\rho\le25$ is computed from the base grid to keep the total number of Gaussians unchanged and then lowered until the actual total exceeds that of the base grid by at most $5\%$.
On Walk this puts about ten times as many Gaussians on the performer as the base grid, and the nine models of \method hold $1{,}214{,}809$ to $1{,}219{,}963$ Gaussians.
In \method, each relocated copy takes the performer assignment of its source, and every $500$ iterations the Gaussians are assigned to the performer anew.
An earlier version exempted from the clamp the performer Gaussians that moved by less than two pixels over their interval in every camera: they kept their pseudo-means, lost their velocities and widened their windows up to four intervals.
With fixed windows, the model with this exemption has a mean PSNR of $30.85$\dB, $0.04$\dB lower, and is less accurate on eight scenes, so \method does not use it.

\paragraph{Compressed file and viewer.}
The file stores a header with the camera calibration followed by the arrays of \cref{sec::package}.
Pseudo-means, log-scales, quaternions, opacity logits, window parameters and the constant SH coefficients are stored at half precision, the higher-order SH coefficients are clipped to $[-1,1]$ and stored in eight bits, each velocity component is quantized to ten bits between its extremes over the kept Gaussians and stored in $16$ bits, and each array is deflated with zlib at level $6$.
The CUDA renderer of \cref{tab::deploy} decodes the attributes once at load time and per frame only evaluates \cref{eq::topac,eq::ctrl,eq::traj} and runs the rasterizer.
The web viewer reads the file with the deflate decoder of the browser, dequantizes the velocities in single precision, sorts the Gaussians that are visible at the current time with a two-pass radix sort on their depth in a worker thread, and, since eight bits round away low-opacity Gaussians, composites back to front into a half-float buffer, which is copied to the eight-bit display once per frame.
Its frame rates in \cref{sec::deploy} include preprocessing, rendering and read-back.

\paragraph{Headset measurement.}
The Quest Pro frame rates are medians of $2$\,s samples over $32$\,s per setting, excluding the first two.
They are measured with the view fixed at camera $0$, at an XR framebuffer of $2880{\times}1584$, or $2016{\times}1108$ at $0.7$ of it.
The compressed models reached the headset over USB, and the transfer time over WiFi was not measured.

\FloatBarrier
\begin{table*}[!tb]\centering\footnotesize
\setlength{\tabcolsep}{4pt}
\caption{\textbf{Our implementation of RetimeGS.} Each part as described in~\cite{retimegs} and as implemented in \rtdag, with the iteration counts of a run of $20$k iterations, which \rtdag scales with the number of iterations.}
\label{tab::retime_spec}
\begin{tabular}{@{}p{0.15\linewidth}p{0.39\linewidth}p{0.42\linewidth}@{}}
\toprule
Part & RetimeGS~\cite{retimegs} & \rtdag\\
\midrule
Temporal opacity & Product of two sigmoids at the window ends, $\gamma=0.005$; the sigmoid of a window end at a clip boundary is replaced by one & Same (\cref{eq::topac}); the sigmoid of a left end before $0.02$ or a right end after $0.98$ is replaced by one\\
Temporal mean & Midpoint of the interval, not optimized & Same\\
Half-widths & $\halfdt$, not optimized; for static Gaussians stretched by whole intervals & Optimized from $\halfdt$; at most $\kappa\,\halfdt$ with $\kappa=1.5$ on the performer; outside it, slow Gaussians widened by $1.25{\times}$ every $3$k iterations\\
Stretching test & Neighbor in an adjacent interval with similar base color and near-zero velocity; pruning with probability $1-\frac{1}{\nu+1}$ after $\nu$ matches & Speed below $0.3$ times the median, outside the performer; no pruning\\
Trajectory & Catmull-Rom spline defined by four control points from a pseudo-mean and three velocities, spaced by $\Delta t$ & Same, spaced by the window length $d_i$ (\cref{eq::ctrl})\\
Rotation & Low-order polynomial in time & Constant\\
Optical flow & WAFT~\cite{waft}, forward and backward & RAFT~\cite{raft}, forward and backward\\
Flow term & Flow maps of each group, with its temporal opacity divided by its value at the captured frame & Motion of the Gaussians whose windows span both frames, normalized by their accumulated opacity, on the pixels they cover\\
Outer control points & Supervised by the flow to the neighboring frames & Same for a window that does not reach the neighboring frame; a regularizer ties the outer to the inner velocity on long windows, and the outer velocities of the Gaussians whose half-widths stay within $\kappa$ half intervals, which include the performer, are frozen once the flow weight is zero\\
Flow schedule & Learning rate $0.5$, decayed exponentially toward $10^{-6}$ after $12$k iterations & Weight $20$, decayed linearly to zero between $10$k and $12$k iterations\\
Triple rendering & All Gaussians and each group with the static Gaussians at every interior captured frame, with the opacity compensation of the flow term & Same renderings; each group with the static Gaussians at the base opacity $\sigma(o_i)$, compared by L1 inside the foreground mask; weight $0.3$\\
Relocation & MCMC every $100$ iterations, minimum opacity $0.01$, score $\sigma(o_i)/(\ell_i+r_i)$ & MCMC every $100$ iterations, minimum opacity $0.005$, score $\sigma(o_i)$\\
Gaussians & One million on DNA-Rendering & $1{,}219{,}520$ on Stage-Capture from the initialization, relocated without growth\\
Initialization & VGGT~\cite{vggt} points of each captured frame without bundle adjustment; velocities from the back-projected flow & \vggto points of the captured frames at the silhouette-consistent scale, as for all retrained methods; zero velocities\\
Losses & gsplat defaults; opacity and scale regularizers of weight $0.01$ and $0.1$ & L1 and D-SSIM ($0.8$, $0.2$) and LPIPS ($0.1$); the same regularizers; scales clamped\\
Schedule & $20$k iterations; learning rates decayed exponentially after $18$k & Same; $40$k iterations in \cref{tab::main}\\
Data and metrics & Stage-Capture at 1K, alternate frames held out; foreground PSNR and SSIM, LPIPS with the background masked & Same; LPIPS on AlexNet\\
\bottomrule
\end{tabular}
\end{table*}
\section{Reproducing RetimeGS}
\label{sec::supp_retime}
Since RetimeGS has released neither code nor the renderings of its test frames, \rtdag implements its paper and supplement~\cite{retimegs}.
\Cref{tab::retime_spec} lists each part as RetimeGS describes it and as we implement it.

\paragraph{Departures from RetimeGS.}
Our implementation optimizes the half-widths of the windows from $\halfdt$ and clamps them on the performer, whereas RetimeGS fixes them at $\halfdt$ and changes them only by stretching.
With the half-widths fixed as RetimeGS describes, the PSNR of \rtdag at $20$k iterations falls on each validation scene, by $0.43$\dB on average, whereas \method, with the allocation, gains from fixing them (\cref{tab::ablation}).
Our stretching selects slow Gaussians outside the performer by their speed, without the neighbor matching and pruning of RetimeGS, so no performer Gaussian is stretched in \rtdag.
The rotation stays constant; with the rotation linear in time, as in STGS~\cite{li2024spacetime}, the mean PSNR on the validation scenes falls by $0.19$\dB for \rtdag at $20$k iterations and by $0.07$\dB for an earlier version of \method.
The flow comes from RAFT instead of WAFT, and the same flow serves both methods.
All retrained methods start from the same \mbox{\vggto} depth, and the flow-aware initialization of RetimeGS, like its MCMC score, lowered the mean accuracy of our implementation (\cref{tab::retime_dev}).
Beyond the description, both methods use a velocity regularizer on long windows, freeze the outer velocities of the Gaussians whose half-widths stay within $\kappa$ half intervals once the flow weight is zero, compare the renderings of each group only inside the foreground mask, clamp the scales and add an LPIPS term.

\begin{table}[!tb]\centering\footnotesize
\setlength{\tabcolsep}{3pt}
\caption{\textbf{Developing \rtdag.} Foreground PSNR$\uparrow$ (dB) on Walk and Bear at $20$k iterations, from development runs on an A100 with an earlier version of the code, except the row \rtdag, which uses the code and configuration of \cref{tab::main} at $20$k iterations. The second block starts from the third row (Clamped) or the fourth (Normalized) and adds parts of RetimeGS that we did not keep.}
\label{tab::retime_dev}
\begin{tabular}{lcc}
\toprule
Implementation & Walk & Bear\\
\midrule
Temporal means and half-widths optimized & 25.00 & 25.16\\
Means fixed, half-widths of all Gaussians clamped & 26.30 & --\\
Means fixed, half-widths of the performer clamped & 27.52 & 27.60\\
\quad + flow term normalized by the accumulated opacity & 28.12 & 27.99\\
\rtdag & 28.44 & 28.64\\
\midrule
\multicolumn{3}{l}{\textit{Parts of RetimeGS that we did not keep}}\\
Clamped + MCMC score $\sigma(o_i)/(\ell_i+r_i)$ & 27.40 & 27.41\\
Clamped + flow-aware initialization & 27.74 & 27.10\\
Normalized + both & 28.00 & 27.78\\
Normalized + both, means and half-widths optimized & 23.50 & 26.11\\
\midrule
Reported in~\cite{retimegs} & 29.99 & 31.27\\
\bottomrule
\end{tabular}
\end{table}

\paragraph{Development of \rtdag.}
\Cref{tab::retime_dev} traces our implementation on Walk and Bear.
Our first version optimized the temporal means and half-widths, which RetimeGS keeps fixed.
Its windows grew to a median of $7.5$ intervals and its means drifted outside the clip, so every frame showed the performer at other times as well.
Fixing the means and clamping the half-widths of the performer gained about $2.5$\dB on both scenes, while clamping every Gaussian, which stopped the background from stretching, gained less on Walk.
Normalizing the rendered flow by the accumulated opacity gained $0.6$ and $0.4$\dB more.
In paired runs on the A100, the control-point flow of \cref{tab::retime_spec}, with its regularizer and freeze, then added $0.07$ and $0.60$\dB.
The row \rtdag comes from the code of \cref{tab::main} and is not paired with the rows above.
The MCMC score and the flow-aware initialization of RetimeGS, alone and together, lowered the accuracy on at least one of the two scenes.
With the means and half-widths optimized as in our first version, the accuracy fell again despite the MCMC score, which favors short windows.
\rtdag ends $1.55$ and $2.63$\dB below the reported values of the two scenes.

\paragraph{Gap to the reported values.}
Over the nine scenes, \rtdag has $28.16$ against $30.08$\dB reported for RetimeGS (\cref{tab::main}).
Our protocol follows the one RetimeGS describes, with $17$ captured frames and the $16$ between them held out, 1K images and foreground metrics.
The description leaves some details open, such as the network of its LPIPS and the configuration of the baselines that it trains inside its own framework, so we keep the reported values in a block of their own in \cref{tab::main}, and the main text compares \method with them only in PSNR, where it is higher on every scene.

\paragraph{Training time.}
With the straightforward implementation, \rtdag took $60.2$ minutes for $20$k iterations per Stage-Capture scene on an A100, close to the $3{,}794$\,s that RetimeGS reports per DNA-Rendering clip at one million Gaussians on an RTX 4090D~\cite{retimegs}.
The shared implementation brings the same $20$k iterations to $20.7$ minutes.

\section{Protocols and Baselines}
\label{sec::supp_proto}

\paragraph{Metrics.}
As in RetimeGS, the foreground PSNR is computed inside the ground-truth foreground mask.
It averages over images the PSNR of the mean squared error inside the mask binarized at $127$.
The foreground SSIM averages the SSIM map, with an $11{\times}11$ Gaussian window of standard deviation $1.5$, over the mask pixels of each image, and the masked LPIPS compares the rendering and the ground truth with both backgrounds set to zero, on AlexNet in \cref{tab::main} and on VGG in \cref{tab::dna,tab::if}; \cref{tab::calib,tab::scenes} give both.
Images with fewer than $10$ mask pixels are skipped, which removes two images of Walk whose performer lies outside the view, so Walk is scored on $510$ images and the other scenes on $512$.
All 4D methods are scored by the same formulas from their renderings, at $1024{\times}750$ on Stage-Capture, and the interpolators from their eight-bit interpolated frames, except in the Stage-Capture PSNR of \cref{tab::main}, which scores the float predictions of FILM and EMA-VFI.

\paragraph{Initialization of the baselines.}
The $100$k points of Deform-GS and 4DGaussians are a subsample of the \vggto points of all captured frames at the silhouette-consistent scale, and STGS receives the same points with the timestamp of their frame in place of its per-frame structure-from-motion points.
These points differ from the initial Gaussians of \rtdag and \method, while their source and scale are shared.

\paragraph{Baseline configurations.}
Deform-GS runs its official code at $40$k iterations.
4DGaussians runs its official multi-view configuration with $3$k coarse and $14$k fine iterations, and a temporal grid of $16$, half the $33$ frames of a clip rounded down, as the configuration file of its authors recommends.
STGS runs the full model of its official code with the configuration of its single-performer Technicolor scene for $25$k iterations.
The official code of Deform-GS and 4DGaussians assumes a centered principal point, so on DNA-Rendering, whose principal points lie up to $109$ pixels off the image center along an axis, both project with the off-center projection matrix of STGS.

\paragraph{Platforms.}
Every run of \rtdag and \method in the tables and figures used an A100, on which every training time we report was measured.
The interpolator, the motion correction and each training run of \method reserve at most $9.5$\,GB of GPU memory.
On the desktop, the compressed models were timed on a Quadro RTX 6000.

\end{document}